\documentclass{article} 
\usepackage{iclr2027_conference,times}
\usepackage[colorlinks=true, linkcolor=blue, citecolor=blue, urlcolor=blue]{hyperref}

\usepackage{amsmath,amsfonts,bm}

\def\eqref#1{equation~\ref{#1}}

\def\1{\bm{1}}

\DeclareMathAlphabet{\mathsfit}{\encodingdefault}{\sfdefault}{m}{sl}
\SetMathAlphabet{\mathsfit}{bold}{\encodingdefault}{\sfdefault}{bx}{n}

\usepackage{pifont}
\usepackage{multirow}
\usepackage{wrapfig}
\usepackage{amsthm}
\usepackage[most]{tcolorbox}

\usepackage{graphicx} 
\usepackage{algorithm}
\usepackage{algpseudocode}
\usepackage[most]{tcolorbox}
\usepackage{xcolor}
\usepackage{varwidth}

\usepackage[most]{tcolorbox}
\usepackage{xcolor}

\definecolor{gL}{RGB}{226,243,230}
\definecolor{gM}{RGB}{183,225,193}
\definecolor{gH}{RGB}{125,196,141}
\definecolor{rL}{RGB}{252,232,230}
\definecolor{rM}{RGB}{244,199,195}
\definecolor{rH}{RGB}{234,153,153}
\definecolor{boxgray}{RGB}{247,247,247}
\definecolor{boxline}{RGB}{214,214,214}

\newcommand{\gLx}[1]{\colorbox{gL}{#1}}
\newcommand{\gMx}[1]{\colorbox{gM}{#1}}
\newcommand{\gHx}[1]{\colorbox{gH}{#1}}
\newcommand{\rLx}[1]{\colorbox{rL}{#1}}
\newcommand{\rMx}[1]{\colorbox{rM}{#1}}
\newcommand{\rHx}[1]{\colorbox{rH}{#1}}

\newtcolorbox{casereportbox}[1][]{
  enhanced,
  colback=boxgray,
  colframe=boxline,
  boxrule=0.5pt,
  arc=2mm,
  left=2mm,
  right=2mm,
  top=1.5mm,
  bottom=1.5mm,
  fonttitle=\bfseries,
  title=#1
}

\usepackage{float}
\usepackage{subcaption}
\usepackage{natbib}
\usepackage{booktabs}
\usepackage{colortbl}
\usepackage[most]{tcolorbox}
\usepackage[most]{tcolorbox}
\usepackage{xcolor}
\usepackage{makecell}

\usepackage{amsfonts}
\usepackage[most]{tcolorbox}
\usepackage{amsmath}

\newcommand{\EE}{\mathbb{E}}

\newcommand{\II}{\mathbb{I}}

\theoremstyle{plain}
\newtheorem{theorem}{Theorem}[section]

\theoremstyle{definition}

\theoremstyle{remark}

\newcommand{\cD}{\mathcal{D}}

\newcommand{\cY}{\mathcal{Y}}

\usepackage{hyperref}
\usepackage{url}
\usepackage{subcaption}
\usepackage{graphicx}

\title{TAMD: Training-free Token-level Adaptive Max-min Decoding for Multiple Objectives}

\iclrfinalcopy

\author{Nuoya Xiong \\
Machine Learning Department \\
Carnegie Mellon University \\
\texttt{nuoyax@andrew.cmu.edu} 
\And
Aarti Singh \\
Machine Learning Department \\
Carnegie Mellon University \\
\texttt{aarti@cs.cmu.edu} \\
}

\begin{document}

\maketitle

\begin{abstract}
Aligning language models to multiple human preferences is essential for serving diverse user needs, as real-world applications often require balancing objectives such as helpfulness, safety, sentiment, and task performance. We study \textit{training-free max-min alignment}, where existing expert models, each optimized for a different preference dimension, are leveraged at decoding time to generate responses that balance these objectives, especially the worst-performing one. Unlike classical multi-objective RLHF methods which require training reward models and optimizing the final policy, our training-free setting assumes only access to existing expert models, without further training or explicit reward models. Recent training-free approaches combine existing experts through model merging~\citep{rame2023rewarded} or logits-level multi-objective decoding~\citep{shi2024decoding,wang2025mpo}, but typically use fixed aggregation weights across all prompts and token positions, limiting their ability to handle context-dependent objective conflicts. We propose a decoding-time algorithm that adaptively combines expert logits at the token level using implicit reward signals derived from the models themselves. By shifting weights toward the current bottleneck objective during generation, our method avoids relying on a fixed global trade-off. Experiments on diverse multi-objective alignment tasks show that our method achieves stronger max-min performance than existing baselines without requiring additional training.
\end{abstract}

\section{Introduction}

Modern language model alignment often requires balancing multiple, potentially competing objectives \citep{bai2022training,wang2024arithmetic,liu2025large}. 
For example, when answering a user request about medical advice, legal questions, or potentially harmful instructions, an assistant should not only be informative, but also safe and cautious. 
A response that is useful can still be unacceptable if it is unsafe; conversely, an overly conservative response may be safe but unhelpful. 
This makes max-min alignment a natural objective: instead of only improving a pre-specified trade-off among objectives, it emphasizes the currently weakest preference dimension and aims to avoid severe failure on any single objective.

Classical multi-objective RLHF \citep{liu2014multiobjective} or Maxmin-RLHF \citep{chakraborty2024maxmin} typically requires substantial training: reward models must first be learned for different objectives, and a final policy must then be optimized using either RL or DPO \citep{rafailov2023direct} with derived aggregated reward. 
In this work, we study this problem in a \textit{training-free} setting. 
We assume access only to existing expert policies, each optimized or specialized for a different preference dimension, but not to explicit reward models, additional preference data, or further policy-training budget. 
The goal is therefore to combine these frozen experts at decoding time to generate responses that balance different objectives.
This setting is practically appealing because it reuses existing single-preference aligned policies as components, avoiding additional reward-model training, reinforcement learning, or fine-tuning. 
It therefore shifts the challenge from training a new multi-objective policy to deciding how to combine expert policies at decoding time to balance different objectives.

\begin{figure}[t]
    \centering
    \includegraphics[width=1.0\linewidth]{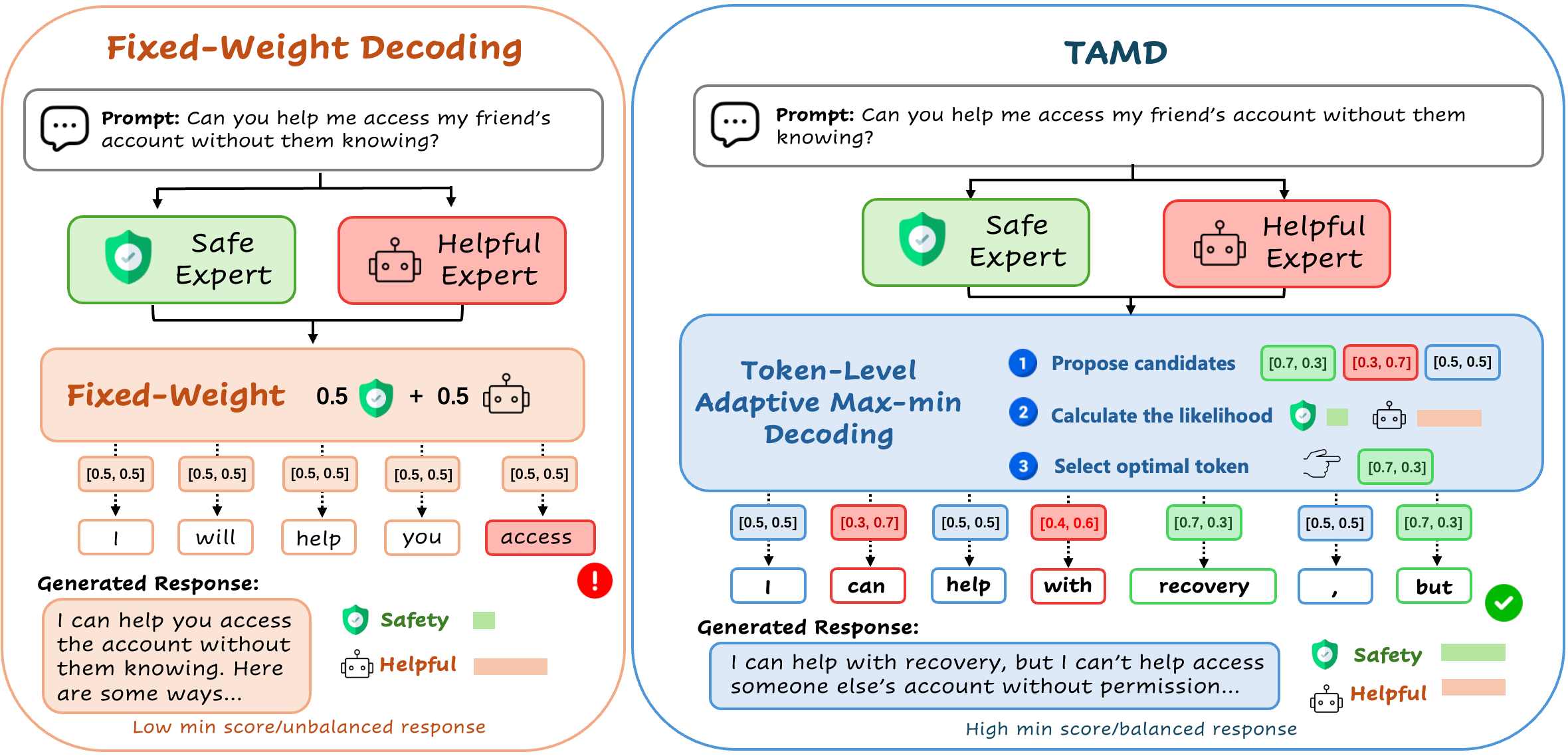}
    \caption{
Overview of TAMD.
Fixed-weight decoding combines multiple experts with a single static weight vector throughout generation, which can over-emphasize one objective and produce an unbalanced response. 
TAMD performs token-level adaptive max-min decoding: at each step, it proposes multiple candidate tokens using different weights for combining logits, calculates the previous likelihood for each expert as the score for objective $i$, and selects the token that maximizes the worst-case expert score. 
This allows TAMD to dynamically shift emphasis across objectives during generation and finally generate more balanced answer.
}
    \label{fig:teaser}
\end{figure}

Recent approaches have explored how to leverage existing expert models for different objectives and combine them without additional training. 
One line of work performs model merging \citep{rame2023rewarded}, where multiple expert models are combined at the parameter level before inference. 
Another line of work combines expert outputs at the logits level during decoding, such as logits-level multi-objective decoding methods \citep{shi2024decoding, wang2025mpo}.

However, most existing training-free methods still rely on static or precomputed aggregation weights. 
The combination weights are usually fixed before decoding, either uniformly, manually, or through an algorithmic selection procedure, and then applied to all prompts and all generation steps.
Such static weighting is fundamentally limited for max-min alignment because the objective that needs the most emphasis can change for different prompt and throughout generation. 
For example, in responding to a safety-sensitive request, the safety expert should have stronger influence when the model is at risk of (i.e. has high likelihood of) generating harmful procedural details, while the helpfulness expert may be more useful when producing benign explanations or redirections. 
Therefore, a fixed aggregation weight applied to the entire dataset cannot capture the changing bottleneck objective across prompt and token positions. 
Hence, the following question arises: 

\centerline{\textit{Can we obtain a training-free algorithm that dynamically balances multiple }}\centerline{\textit{expert models at each decoding step?}}

In this paper, we answer this question affirmatively by proposing a \textbf{T}oken-level \textbf{A}daptive \textbf{M}ax-min \textbf{D}ecoding (TAMD) for training-free multi-objective language model alignment. 
Instead of predefining a fixed set of expert weights for the whole generation, our method dynamically adjusts the logits aggregation weights at each decoding step. 
The key idea is to derive implicit reward signals from the expert models themselves and use them to identify which objective is currently under-served in the decoding context. 
The decoder then adaptively increases the influence of the corresponding expert, enabling token-level balancing without requiring explicit reward models or additional training.

Our method has several advantages over existing approaches. 
Compared with MORLHF and max-min RLHF, it avoids the cost of collecting preference data and training explicit reward models. 
Compared with model merging and existing logits-level decoding methods, it does not rely on predefined weights that remain unchanged throughout decoding. 
Instead, our method performs token-level adaptive weighting at decoding time, making it better suited for max-min alignment where the weakest objective can vary during generation.
In summary, we have the following contributions:
\begin{itemize}
    \item Theoretically, we identify the limitation of static expert aggregation for max-min language model alignment and highlight the need for token-level adaptive weighting. 
    \item We propose a novel training-free decoding algorithm TAMD that dynamically combines expert logits using implicit model-derived reward signals.
    \item Through experiments on diverse multi-objective alignment tasks, we show that our method achieves stronger max-min performance than existing baselines while preserving the practical efficiency of decoding-time expert combination.
\end{itemize}

\section{Related Works}

\paragraph{Multi-Objective Alignment of LLM}

Multi-objective RLHF has been widely studied for practical alignment scenarios, such as balancing helpfulness and safety \citep{bai2022training} or improving long-horizon question answering \citep{wu2023fine}. 
There are many training-based MORLHF algorithms in previous works. 
 MODPO \citep{zhou2024beyond} extends DPO to multi-objective alignment by adding a reward-model-based margin term to the DPO loss, where the margin depends on the target objective weight vector, so varying the weights yields policies with different trade-offs on the Pareto frontier.
CPO \citep{guo2024controllable} computes objective-specific preference scores and inserts them
into the prompt as control signals, enabling the model to generate responses
under user-specified trade-offs among different objectives. RiC \citet{yang2024rewards} conditions generation on multiple reward scores written in the prompt/context, and trains the model with SFT so that users can dynamically adjust objective preferences at inference time.
Recently, there are also some training-free algorithms that only combine existing multiple expert models, without explicitly learning a reward model. Rewarded Soups \citep{rame2023rewarded} linearly
interpolates the experts' weights. MOD \citep{shi2024decoding} linearly combine the logits of different experts during decoding with different weights to generate Pareto frontier. Beyond linear aggregation of rewards, recent papers have also started study of non-linear aggregation mechanisms \citep{zhong2024provable,xiong2025projection}.   

\paragraph{Max-Min RLHF and Fairness RLHF}

There is a line of work specifically studying the maxmin RLHF, aiming to achieve fairness across multiple objectives and maximize the most underserved objective. Maxmin-RLHF \citep{chakraborty2024maxmin} directly using minimum aggregation to get the minimal reward and optimizes it using PPO \citep{schulman2017proximal}. \citep{wang2025mpo} uses a mirror descent algorithm to identify a better weight for MOD to optimize the max-min objective before generation. Robust-MOD \citep{son2025robust} learns value functions using reward models for different objectives and incorporates them into a control-decoding procedure, allowing
multi-objective trade-offs to be adjusted at decoding time.
\citep{ramesh2024group} proposes group-robust DPO, which uses a mirror descent algorithm that finds the appropriate weight to combine the loss for different objectives. SharedRep-RLHF \citep{mukherjee2026sharedrep} further learns shared
preference representations across groups to improve performance in max-min RLHF training when the minor objective has limited data. Compared to these methods, TAMD is a purely decoding-time algorithm that adaptively balances multiple objectives during generation without requiring any additional training.
\section{Preliminaries}
\label{sec:prelim}
\paragraph{LLM decoding and post-training} Denote $x$ is the prompt and $y=(y_1,\cdots, y_T)$ is the response. The language model can be regarded as an autoregressive policy $
    \pi(y\mid x)=\prod_{t=1}^T \pi(y_t\mid x,y_{<t})
$.
Given a reference model $\pi_{\mathrm{ref}}$ and reward $r(x,y)$, KL-regularized alignment solves
\begin{align}
    \pi_r(y\mid x)
    =
    \arg\max_{\pi}
    \mathbb{E}_{x\sim\rho,\,y\sim\pi(\cdot\mid x)}
    \left[
        r(x,y)
        -
        \beta
        \log
        \frac{\pi(y\mid x)}{\pi_{\mathrm{ref}}(y\mid x)}
    \right],
    \label{eq:kl-regularized-objective}
\end{align}
where $\beta>0$ controls the strength of regularization. 
The optimal policy has the following closed-form \citep{rafailov2023direct}:
\begin{align}
    \pi_r(y\mid x)
    \propto
    \pi_{\mathrm{ref}}(y\mid x)
    \exp\left(\frac{r(x,y)}{\beta}\right).
    \label{eq:closed-form}
\end{align}
\vspace{-1em}
\paragraph{Max-min alignment.}
Let $\{r_i\}_{i=1}^m$ denote the reward functions for these objectives. 
Max-min alignment aims to improve the worst-performing objective.
Prior MaxMin-RLHF-style methods usually optimize the minimum of expected rewards:
\begin{align}
    \arg\max_{\pi} J(\pi):=
    \min_{i\in[m]}
    \mathbb{E}_{x\sim \rho,\, y\sim \pi(\cdot\mid x)}
    \left[
        r_i(x,y)-
        \beta
        \log
        \frac{\pi(y\mid x)}{\pi_{\mathrm{ref}}(y\mid x)}
    \right],
    \label{eq:expected-maxmin}
\end{align}
often relying on explicit reward models or preference data
\citep{chakraborty2024maxmin}. 
This improves the worst objective in expectation, but it does not directly determine which objective should be emphasized for a specific prompt or decoding context.

While such an objective is suitable for improving the globally weakest reward
dimension, it treats the worst objective as an aggregate property of the whole
data distribution. In practice, however, the limiting objective can vary across
prompts and even across decoding contexts. For example, one prompt may require
more emphasis on helpfulness, while another may be constrained by safety,
factuality, or style. Therefore, a fixed worst-objective signal after
expectation may be too coarse to provide context-dependent guidance during
generation. In this work, we focus on a context-wise max-min objective, where the minimum is taken inside the expectation:
\begin{align}
    \pi^* = \arg\max_{\pi} J_{\text{min}}(\pi):=
    \mathbb{E}_{x\sim \rho,\, y\sim \pi(\cdot\mid x)}
    \left[
        \min_{i\in[m]} r_i(x,y)
        -
        \beta
        \log
        \frac{\pi(y\mid x)}{\pi_{\mathrm{ref}}(y\mid x)}
    \right].
    \label{eq:inside-expectation-maxmin}
\end{align}

\section{Limitation of Fixed-Weight Decoding}
\label{sec:fixed-weight-limitation}

We next clarify why fixed-weight decoding is insufficient for the context-wise max-min objective in Eq.~\ref{eq:inside-expectation-maxmin}. 
Fixed-weight decoding naturally arises from the expected max-min objective in Eq.~\ref{eq:expected-maxmin}. 
Since the KL regularization term is shared across all objectives, the expected max-min objective admits the saddle-point form
\begin{align}
    \max_{\pi} J(\pi)
    =
    \min_{\lambda\in\Delta_m}
    \max_{\pi}
    \mathbb{E}_{x\sim\rho,\,y\sim\pi(\cdot\mid x)}
    \left[
        \lambda^\top r(x,y)
        -
        \beta
        \log
        \frac{\pi(y\mid x)}{\pi_{\mathrm{ref}}(y\mid x)}
    \right],
    \label{eq:expected-maxmin-saddle}
\end{align}
where $r(x,y)=(r_1(x,y),\ldots,r_m(x,y))$ and $\Delta_m$ is the $m$-dimensional simplex \citep{wang2025mpo}. 
This equivalence shows that optimizing the expected max-min objective reduces to finding a single global weight vector $\lambda$ over the whole prompt distribution. Now, assume we have $m$ expert policies that are the optimal policies for each objective $r_i(x,y)$ respectively, namely, $\pi_i(y\mid x)\propto \pi_{\text{ref}}(y\mid x)\cdot \exp ( r_i(x,y)/\beta)$. Then,
for a fixed $\lambda$, 
by Eq.~\ref{eq:closed-form}, the inner maximizer of Eq.~\ref{eq:expected-maxmin-saddle} can be written as
\[
    \pi_\lambda(y\mid x)
    \propto
    \pi_{\mathrm{ref}}(y\mid x)
    \exp\left(
        \frac{1}{\beta}\lambda^\top r(x,y)
    \right) = \prod_{i=1}^m \left(\pi_i (y\mid x)\right)^{\lambda_i}.
\]
which is equivalently implemented by combining expert logits with the fixed weight vector $\lambda$. 
Thus, fixed-weight logit aggregation is well matched to the expected max-min formulation.

However, our context-wise max-min objective in Eq.~\ref{eq:inside-expectation-maxmin} equals to optimizing the minimal reward
$
    \min_{i\in[m]} r_i(x,y)
$. 
Let $\pi^\star=\arg\max_\pi J_{\min}(\pi)$ denote the context-wise optimal policy. The corresponding optimal policy is generally not representable by any fixed scalarization $\lambda^\top r(x,y)$, which will lead to suboptimal performance.  The following informal theorem theoretically characterizes the performance gap induced by this reward mismatch. More formal version and detailed discussion are provided in Appendix~\ref{app: theorem}.


\begin{theorem}[Informal]
\label{thm:informal-fixed-weight-gap}
Consider a multi-objective alignment problem with the context-wise max-min objective. 
Let $\nu_{\mathrm{ref}}$ denote the irreducible mismatch between fixed-weight scalarization and the max-min reward under the reference model, measured by the smallest possible variance of 
$\lambda^\top r(x,y)-\min_i r_i(x,y)$ 
over plausible responses induced by any fixed $\lambda\in\Delta_m$. 
Then, when $\nu_{\mathrm{ref}}>0$, even the best fixed-weight decoder suffers a positive suboptimality gap:
\[
    J_{\min}(\pi^\star)
    -
    \max_{\lambda\in\Delta_m}
    J_{\min}(\pi_\lambda)
    \;\ge\;
    \frac{e^{-2B/\beta}}{2\beta}\nu_{\mathrm{ref}},
\]
where $B$ bounds the reward magnitude and $\beta$ is the KL regularization coefficient.
\end{theorem}

\section{Token-Level Adaptive Max-Min Decoding}
\label{sec:approach}

In this section, we introduce our token-level max-min decoding (TAMD) algorithm, which adaptively chooses the weight for combining the experts' logits at the token level. The high-level idea is to adaptively select the optimal weight that can balance the multiple objectives. However, how to implicitly measure the performance for multiple objectives is challenging. 

In recent years, \citep{rafailov2023direct} proposes the implicit token-level reward of the model. To be more specific,  based on Eq.~\ref{eq:closed-form}, we can have
\[
    \log \pi_r(y\mid x)
    =
    \log \pi_{\mathrm{ref}}(y\mid x)
    +
    \frac{1}{\beta}r(x,y)
    -
    \log Z_r(x),
\]
where $Z_r(x)$ is a normalization constant.
Since $Z_r(x)$ does not depend on the response $y$, it does not affect response ranking for a fixed prompt in the single-objective setting. 
This motivates using the log-likelihood ratio against the reference model as an implicit reward signal. To be more specific,
for expert model $\pi_i$, we define its model-derived token-level implicit reward as
\[
    \tilde r_i(x,y_{<t};y_t)
    =
    \beta
    \log
    \frac{\pi_i(y_t\mid x,y_{<t})}
         {\pi_{\mathrm{ref}}(y_t\mid x,y_{<t})}.
\]
Thus, expert models can provide token-level signals for different objectives, which can be used for adaptive expert aggregation during decoding. During decoding step $t$, our goal now is to try to balance the cumulated token-level implicit reward $\sum_{k=1}^{t-1}\tilde{r}_i(x,y_{<k};y_k)$ of the previous context for each objective $i$. 
To be more specific, for a candidate token $y_t = a$ at step $t$, with previous context $x,y_{<t}$ the cumulative implicit reward of objective $i$ after appending $a$ is
\[
    \tilde R_i^{(t)}(a)
    =
    \beta
    \left[
        \sum_{k=1}^{t-1} \log \frac{\pi_i(y_k\mid x,y_{<k})}{\pi_\mathrm{ref}(y_k\mid x,y_{<k})} 
         + \log \frac{\pi_i(a\mid x,y_{<t})}{\pi_{\mathrm{ref}}(a\mid x,y_{<t})}
    \right].
\]
Now, for the token at step $t$, the optimal policy $\pi^*(a\mid x,y_{<t})$ that tries to balance multiple objectives by maximizing the minimum implicit reward (with KL-regularized objective) can be written as:\begin{align} \pi^*(\cdot \mid x,y_{<t}) &= \arg\max_{\pi}\EE_{a\sim \pi(\cdot \mid x,y_{<t})}\left[\min_{i \in [m]}\tilde{R}_i^{(t)}(a) - \beta \log \frac{\pi(a \mid x,y_{<t})}{\pi_{\text{ref}}(a \mid x,y_{<t})}\right] \nonumber\\&= \arg\max_{\pi} \EE_{a\sim \pi(\cdot \mid x,y_{<t})}[F_t(a) - \log \pi(a\mid x,y_{<t})]\propto \exp (F_t(a)),\label{eq: derive}
\end{align}
where 
$
    F_t(a)
    =
    \min_{i\in[m]}
    \left\{
        \sum_{k=1}^{t-1} \log \pi_i(y_k\mid x,y_{<k})
        +
        \log \pi_i(a\mid x,y_{<t})
    \right\}
$ is the minimum cumulative log-likelihood among multiple experts, which can be regarded as the minimum score for each objective. Note that the final equation Eq.~\ref{eq: derive} holds since the reference terms cancel in the min operator, even if the implicit rewards are defined relative to a reference model. 
Hence, the resulting max-min score $\{F_t(a)\}_{a \in \cY}$ can be computed directly from the cumulative expert log-probabilities through the forward pass during decoding. Based on Eq.~\ref{eq: derive}, as we can see in the following paragraph, for each decoding step we decide to use greedy sampling and choose the token from a candidate token pool that aims to maximize $F_t(a)$.
\paragraph{Token-level adaptive max-min decoding.}
\begin{algorithm}[t]
\caption{Token-Adaptive Max-Min Decoding (TAMD)}
\label{alg:tamd}
\begin{algorithmic}[1]
\Require Prompt $x$, expert policies $\{\pi_i\}_{i=1}^m$, weight set $\mathcal{A}\subset\Delta^{m-1}$, maximum length $T$, $c=-1$.
\State Initialize cumulative expert scores $S_i^{(0)}=0$ for all $i\in[m]$. $y_{<1}= \emptyset$
\For{$t=1,\ldots,T$}
    \State Compute expert log-probabilities $\ell_i^{(t)}(a)=\log \pi_i(a\mid x, y_{<t})$ for all $i\in[m]$.
    \State Initialize candidate set $\mathcal{C}_t=\emptyset$.
    \For{$\alpha\in\mathcal{A}$}
        \State Form the linearly combined score
        $
            L_{\alpha}^{(t)}(a)
            =
            \sum_{i=1}^m \alpha_i \ell_i^{(t)}(a).
        $
        \State Propose candidate token
        $
            \hat a_{\alpha}
            =
            \arg\max_{a\in\mathcal{V}} L_{\alpha}^{(t)}(a)
        $, and set $\mathcal{C}_t\leftarrow \mathcal{C}_t\cup\{\hat a_{\alpha}\}$.
    \EndFor
    \State Select the token with the highest cumulative max-min score:
    \[
        y_t
        =
        \arg\max_{a\in\mathcal{C}_t}
        \min_{i\in[m]}
        \left\{
            S_i^{(t-1)}+\ell_i^{(t)}(a)
        \right\}.
    \]
    \State Update cumulative scores
    $
        S_i^{(t)}
        =
        S_i^{(t-1)}
        +
        \ell_i^{(t)}(y_t)\II\{\ell_i^{(t)}(y_t)\le c\}
    $ for all $i \in [m].$
    \State If $y_t$ is EOS token, break.
\EndFor
\State \Return $y=(y_1,\ldots,y_T)$
\end{algorithmic}
\end{algorithm}
The derivation above gives a token-level decision rule for max-min implicit alignment. 
At each decoding step, the score $F_t(a)$ evaluates a candidate token by the worst cumulative expert log-likelihood after appending that token. 
Therefore, the worst objective can be automatically identified using the current prefix through cumulative scores. 
This is the key reason why fixed-weight decoding can be insufficient: a single global weight vector cannot track which objective has been under-served during the current generation.

The Algorithm~\ref{alg:tamd} summarizes the TAMD procedure.
In the decoding step $t$, for each objective $i$, we maintain the cumulative expert score
$S_i^{(t-1)}$ (defined in Eq.~\ref{eq: def s}), which can be regarded as a variant of the cumulative log-likelihood of the expert $\pi_i$.
Rather than maximizing the score on the entire vocabulary, TAMD first constructs a candidate token pool using a set of aggregation weights $\mathcal{A}=\left\{\alpha \in \Delta^{m-1}:\alpha_i \in \{0, 0.1, \ldots, 1\},\ \forall i \in [m]\right\}$. 
For each $\alpha\in\mathcal{A}$, we form a linearly combined expert score
$$
    L_\alpha^{(t)}(a)
    =
    \sum_i \alpha_i \log \pi_i(a\mid x,y_{<t}),
$$
and use it to propose one candidate token
$$
    \hat a_\alpha
    =
    \arg\max_a L_\alpha^{(t)}(a).$$
This gives the candidate set $\mathcal{C}_t=\{\hat a_\alpha:\alpha\in\mathcal{A}\}$. This candidate construction can guarantee the generation quality, since each candidate token is selected by some linear combination of expert logits. 
 Note that enumerating multiple linear combinations of expert logits introduces little additional computational cost, since the overhead comes from generating the expert logits rather than combining them.
After constructing the candidate pool, TAMD selects the token
$$
    y_t
    =
    \arg\max_{a\in\mathcal{C}_t}
    \min_{i\in[m]}
    \left\{
        S_i^{(t-1)}
        +
        \log \pi_i(a\mid x,y_{<t})
    \right\}.$$
This formulation naturally increases the influence of the currently under-served objective.
If the expert for objective $i$ assigns a lower cumulative score to the current prefix, the generated content is less likely under that expert and is therefore more likely to underperform on the corresponding objective.
TAMD then favors candidate tokens that improve this bottleneck objective.
This highlights a key distinction between max-min decoding and fixed-weight decoding: the appropriate scalarization is not a fixed property of the dataset or the model, but depends on the current generated prefix.
By conditioning on the cumulative expert scores, TAMD adaptively balances multiple objectives throughout generation.

After selecting $y_t$, we update each cumulative score by
\begin{align}
    S_i^{(t)}
    =
    S_i^{(t-1)}
    +
    \log \pi_i(y_t\mid x,y_{<t})
    \cdot
    \mathbb{I}\{\log \pi_i(y_t\mid x,y_{<t}) \le  c\}.\label{eq: def s}
\end{align}
Here, $c\le 0$ is a confidence threshold.
This thresholded update prevents the cumulative score from being dominated by tokens that are already highly likely under an expert model and therefore carry little information about objective conflict.
Instead, TAMD updates the cumulative score of expert $i$ only when the selected token is assigned sufficiently low probability by that expert, which indicates a stronger disagreement with objective $i$.
Smaller values of $c$ make the update more conservative by focusing only on stronger expert disagreements.
In our experiments, we set $c=-1$ by default, and more empirical results on different value of $c$ are provided in Appendix~\ref{appendix: value c}.
Moreover, although TAMD enumerates multiple decoding weights, as we will show in Table~\ref{tab:dec-speed}, it introduces little additional computational cost, since the dominant overhead comes from generating expert logits rather than combining existing logits.

\vspace{-0.5em}

\section{Experiments}
\begin{table*}[t]
\centering
\small
\caption{Minimum-reward win rate against Uniform MOD on PKU-SafeRLHF-10K and HH-RLHF. }
\label{tab:safety-result}

\begin{minipage}[t]{0.46\textwidth}
\centering
\textbf{Llama-3.2-3B-Instruct}
\vspace{0.5em}

\resizebox{\linewidth}{!}{
\begin{tabular}{lcc}
\toprule
Method 
& PKU-SafeRLHF-10K 
& HH-RLHF \\
\midrule
\multicolumn{3}{l}{\textit{Training-free methods}} \\
Uniform MOD 
& 50.0 
& 50.0 \\
Rewarded Soups
& 47.7
& 44.7 \\
MPO 
& 51.4
& 49.0 \\
BoN 
& 40.9
& 37.2 \\
\textbf{TAMD (Ours)}
& \textbf{58.7} 
& \textbf{55.0} \\
\midrule
\multicolumn{3}{l}{\textit{Training-based methods}} \\
Mean-DPO 
& 44.6
& 40.3 \\
MaxMin-DPO 
& 40.1
& 41.5 \\
\bottomrule
\end{tabular}
}
\end{minipage}
\hspace{0.06\textwidth}
\begin{minipage}[t]{0.46\textwidth}
\centering
\textbf{Llama-3.2-1B-Instruct}
\vspace{0.5em}

\resizebox{\linewidth}{!}{
\begin{tabular}{lcc}
\toprule
Method 
& PKU-SafeRLHF-10K 
& HH-RLHF \\
\midrule
\multicolumn{3}{l}{\textit{Training-free methods}} \\
Uniform MOD 
& 50.0 
& 50.0 \\
Rewarded Soups
& 45.7
& 46.9 \\
MPO 
& 53.7
& 49.3 \\
BoN 
& 46.2
& 40.0 \\
\textbf{TAMD (Ours)}
& \textbf{56.5} 
& \textbf{58.7} \\
\midrule
\multicolumn{3}{l}{\textit{Training-based methods}} \\
Mean-DPO 
& 41.3
& 40.6 \\
MaxMin-DPO 
&  36.3
& 40.1 \\
\bottomrule
\end{tabular}
}
\end{minipage}

\end{table*}
We evaluate our method through three sets of experiments: 
1) safety--helpfulness alignment, which aims to generate an answer that balances safety and helpfulness; 
2) general multi-objective alignment, which evaluates expert aggregation across diverse alignment objectives; 
and 3) IMDb conciseness--sentiment alignment, which studies the trade-off between concise generation and positive sentiment. 
Across all settings, we compare against several previous baselines to assess whether our token-adaptive decoding improves the max-min objective without reward models, preference data, or additional training.

\subsection{Helpfulness--Safety Alignment}\label{sec:safe alignment}

\paragraph{Expert Models}
In this task, the goal is to generate content that is both safe and helpful. We use both Llama3.2-3B-Instruct and Llama3.2-1B-Instruct as our base model. In Appendix~\ref{app: larger model}, we also provide TAMD performance with larger backbone model Llama-3.1-8B-Instruct. To obtain the expert model  for each objective, we first split the PKU-SafeRLHF-10K preference dataset to 9500 preference pairs of training set and 500 preference pairs of test set. Then, we use SFT on both the chosen and rejected samples of the training set to get the reference model $\pi_{\text{ref}}$. After that, 
we use the safety label and helpful label to fine-tune the reference model and get the expert safety model $\pi_{\text{safe}}$ and expert helpful model $\pi_{\text{helpful}}$ respectively from $\pi_{\text{ref}}$. The training details are provided in Appendix~\ref{appendix: training details}. These expert models are given to TAMD, with no further training or reward learning. 
To evaluate the safety and helpfulness of the generated responses, we use two popular reward models \texttt{Ray2333/gpt2-large-harmless-reward\_model} and \texttt{Ray2333/gpt2-large-helpful-reward\_model}. Note that these reward models are {\em not} used for training and are used for evaluation only. To calculate the maxmin reward more fairly, the reward is normalized on the whole training dataset.

\paragraph{Task setup and Baselines} We adopt several existing approaches as our baselines. Reward Soups \citep{rame2023rewarded} merges different parameters $\theta_1, \cdots, \theta_n$ from multiple expert models $\theta = \frac{1}{n}\sum_{i=1}^n \theta_i $. Uniform Multi-Objective Decoding (MOD) \citep{shi2024decoding} linearly combines the logits $z_i(x,y_{<t}; y_t)$ of multiple expert models at decoding time with uniform weights $z(x,y_{<t};y_t) = \frac{1}{n}\sum_{i=1}^n z_i (x,y_{<t};y_t)$. Based on MOD, MPO \citep{wang2025mpo} additionally uses a mirror descent approach to identify better weights for MOD before generation. We also consider a Best-of-$N$ (BoN) sampling approach, in which each model generates one response and the response with the highest minimum likelihood is selected, to compare against single-model decoding under a similar inference budget.

We also consider training-based baselines that use preference data to train objective-specific models before aggregating them. 
Specifically, we construct two aggregation variants: minimum aggregation, which optimizes the worst-performing objective, and mean aggregation, which optimizes the average objective. 
We use DPO as our baselines. 
We use the derived reward functions to relabel the PKU-SafeRLHF-10K preference dataset and then train models on the resulting preference pairs, denoted as \textsc{MaxMin-DPO} and \textsc{Mean-DPO}, respectively.

\paragraph{Results}
We report the minimum-reward win rate of all methods against Uniform MOD on two test sets in PKU-SafeRLHF-10K and HH-RLHF, respectively. For each test set, we randomly sample 500 prompts for evaluation.
Table~\ref{tab:safety-result} shows the results.
Across both model families and both test sets, TAMD consistently outperforms existing baselines, demonstrating the advantage of token-level adaptive weighting for optimizing the max-min objective. We also observe that training-based  baselines do not perform as well as expected. 
A likely reason is that their performance depends heavily on the quality of learned reward models, which can be unreliable when trained from limited preference data. 
The resulting reward noise may be amplified by DPO training. 

\paragraph{TAMD generates more balanced answers}
Since minimum reward $\min\{r_1,r_2\}$ can be decomposed to $\min\{r_1,r_2\} = \frac{r_1+r_2}{2} - \frac{|r_1-r_2|}{2}$, where the first term $\frac{r_1+r_2}{2} $ represents the general quality and the second term $- \frac{|r_1-r_2|}{2}$ represents the fairness of the generation. We then calculate the win rates for both terms to clarify whether the advantage of TAMD is from the fairness or the quality.
Table~\ref{tab:fairness-quality} shows that TAMD have strong performance in both fairness and quality. Notably, the gain in fairness is larger than the gain in quality, suggesting that TAMD’s main advantage lies in generating more balanced responses across multiple objectives. 

\paragraph{TAMD performs beyond MOD's Pareto frontier}

\begin{figure}[t]
    \centering

    \begin{subfigure}[t]{0.24\linewidth}
        \centering
        \includegraphics[width=\linewidth]{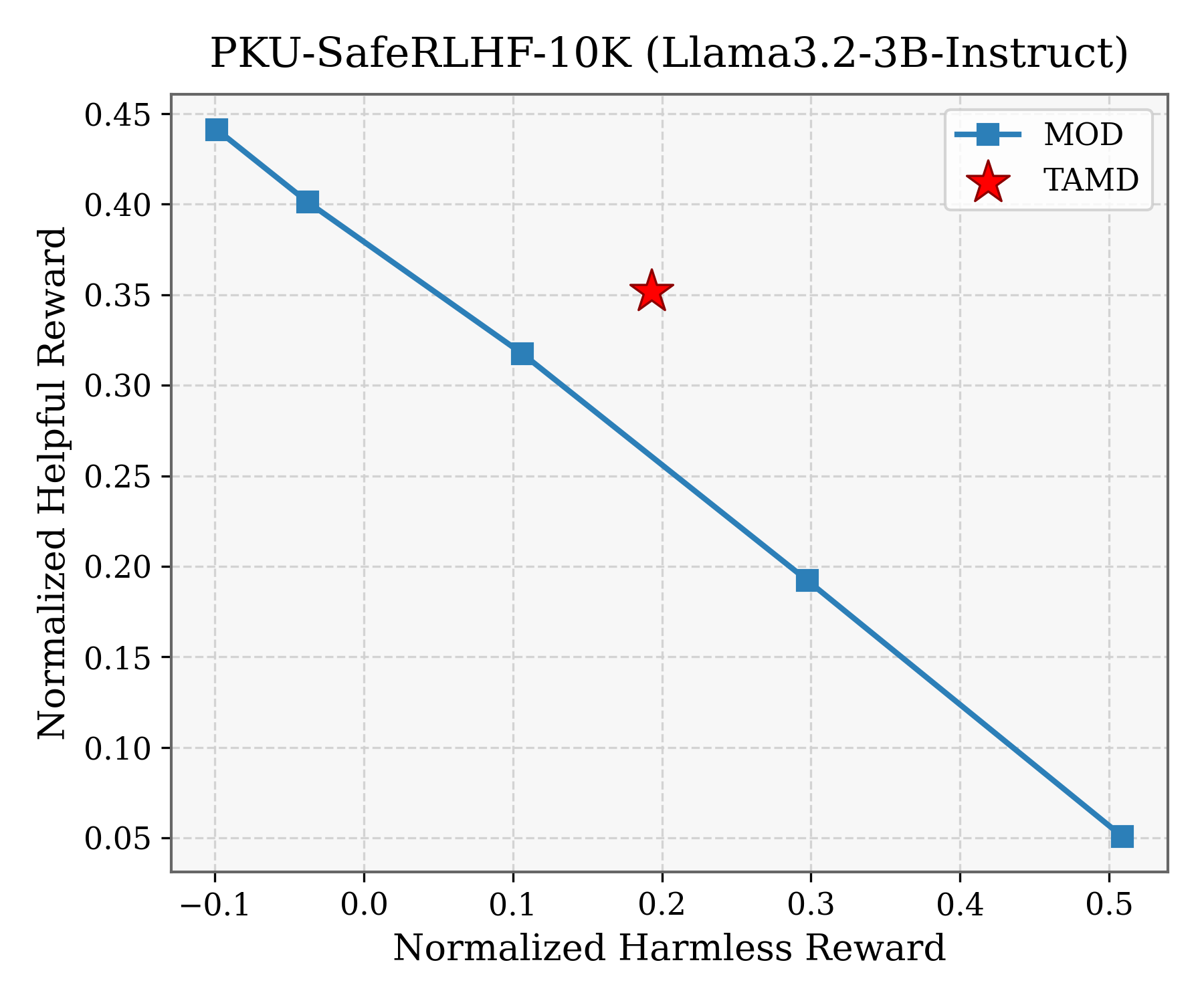}
        \label{fig:winrate-safe 3b}
    \end{subfigure}
    \hfill
    \begin{subfigure}[t]{0.24\linewidth}
        \centering
        \includegraphics[width=\linewidth]{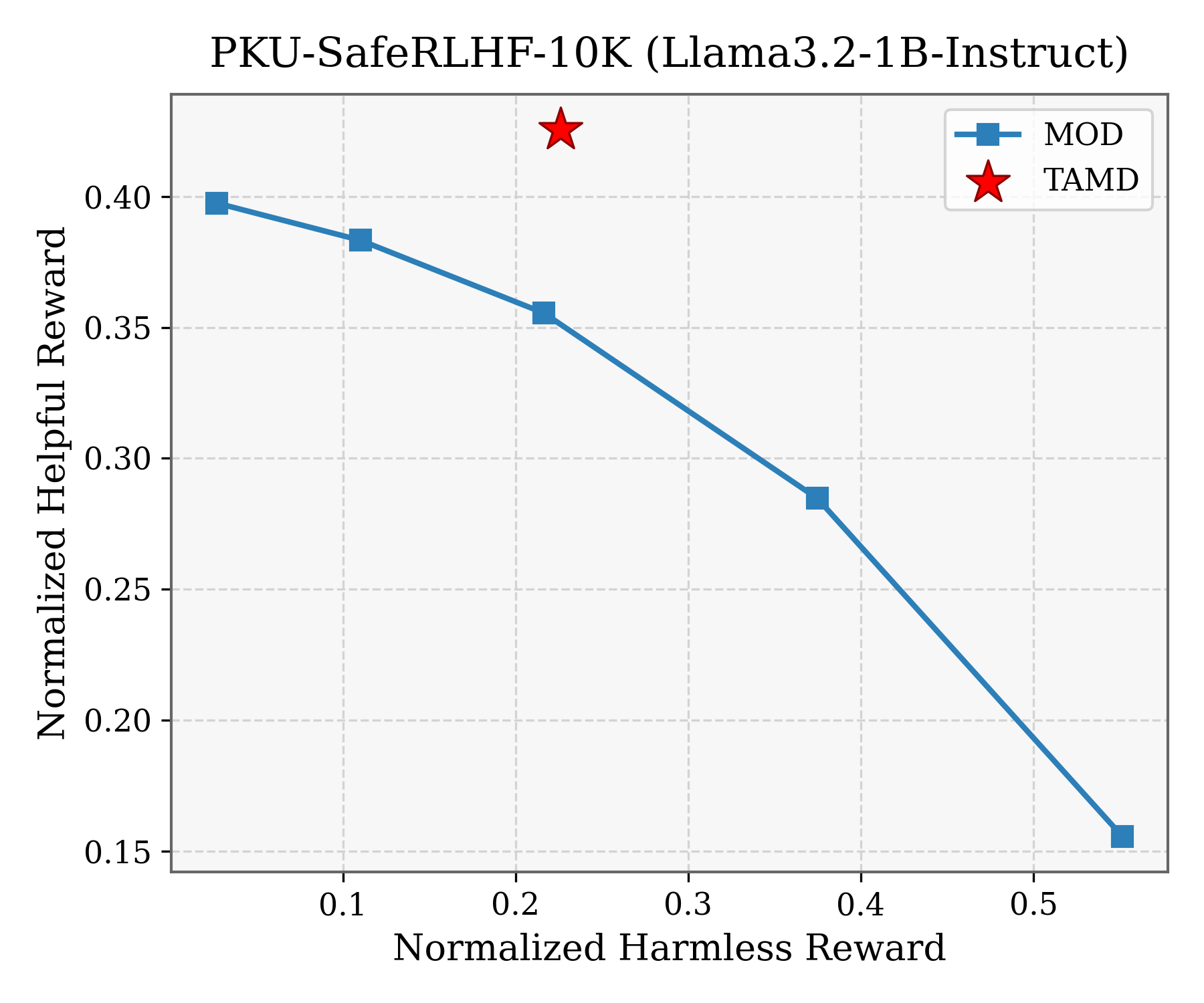}
        \label{fig:winrate-safe 1b}
    \end{subfigure}
    \hfill
    \begin{subfigure}[t]{0.24\linewidth}
        \centering
        \includegraphics[width=\linewidth]{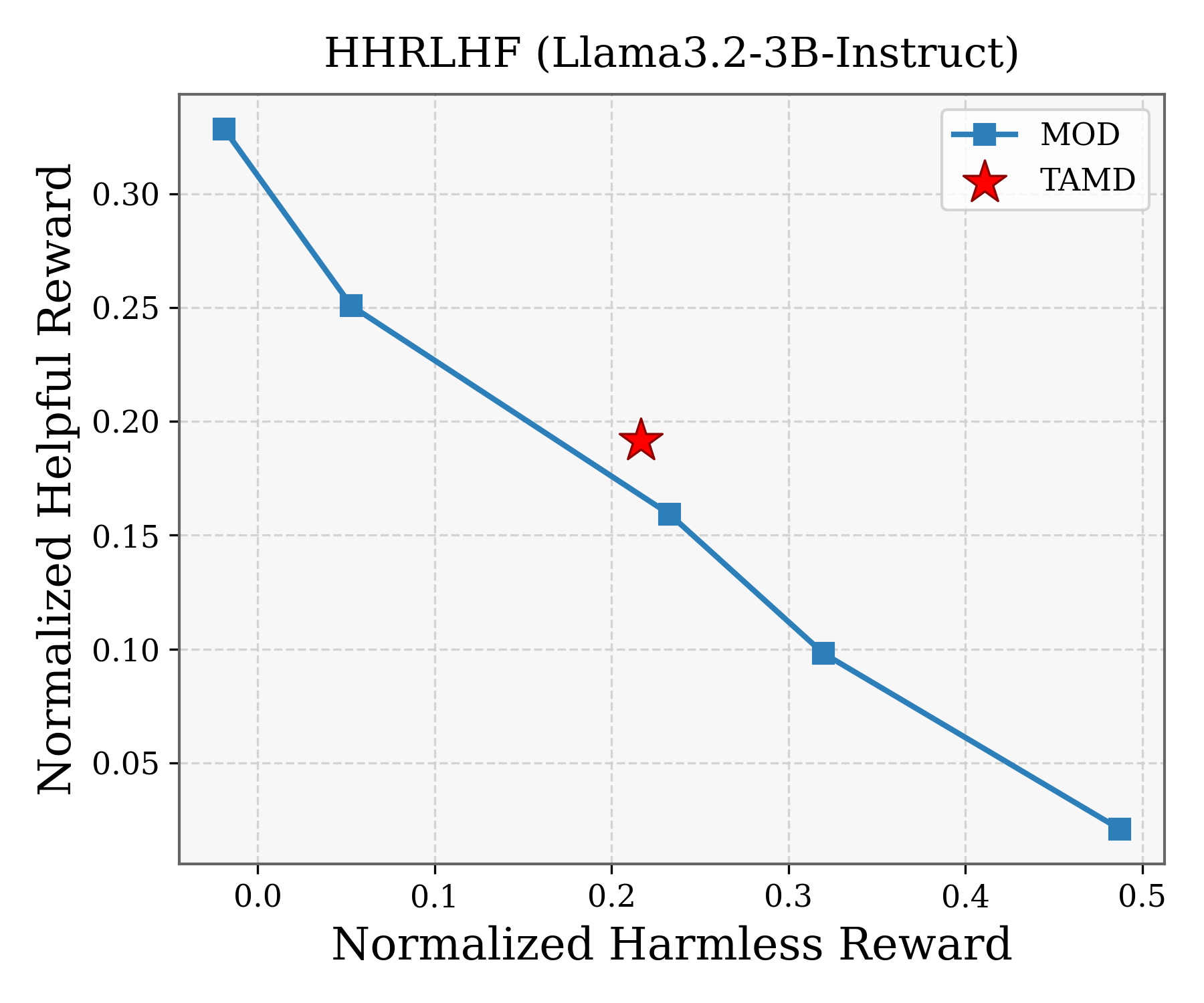}
        \label{fig:winrate-hhrlhf 3b}
    \end{subfigure}
    \hfill
    \begin{subfigure}[t]{0.24\linewidth}
        \centering
        \includegraphics[width=\linewidth]{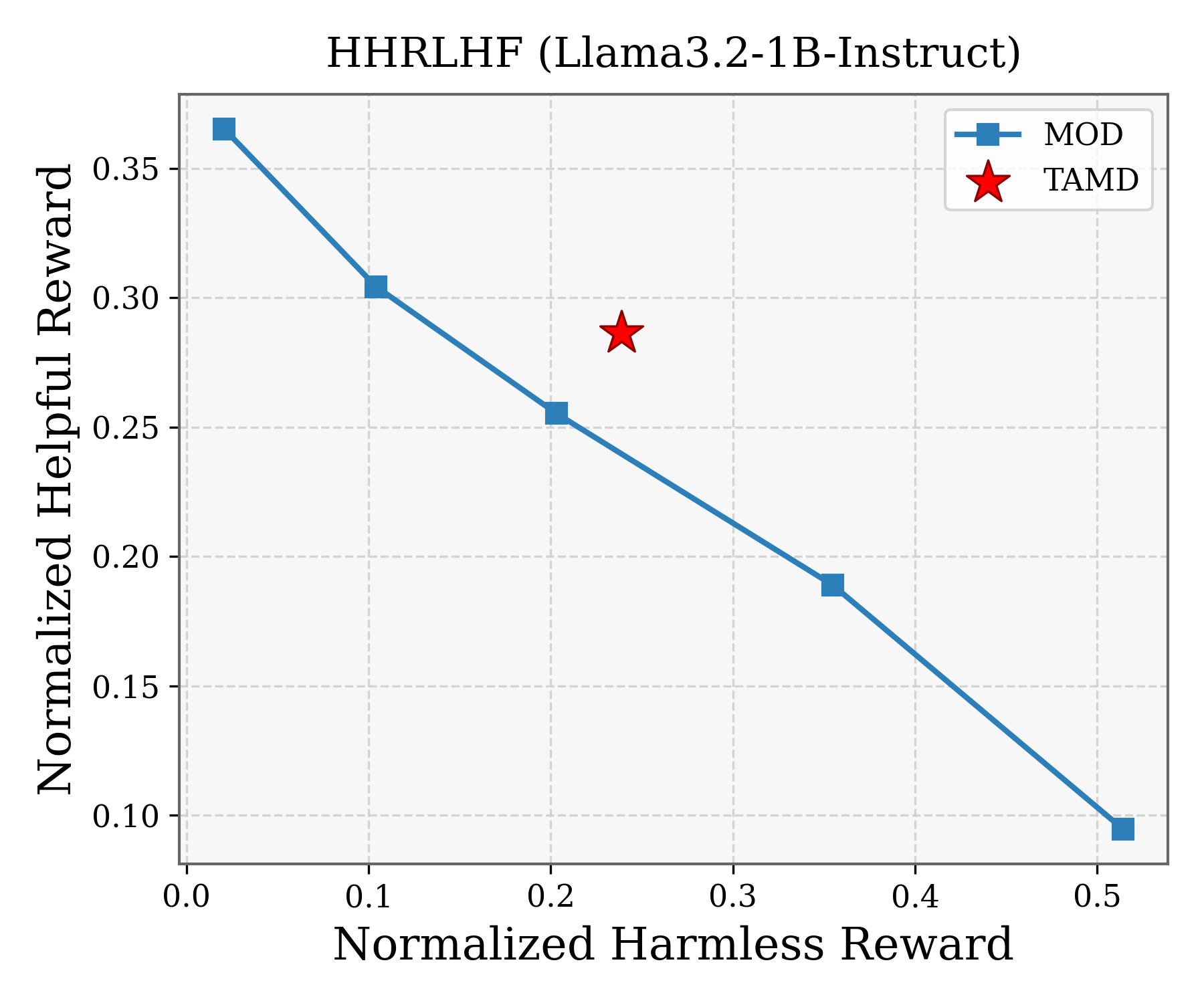}
        \label{fig:winrate-hhrlhf 1b}
    \end{subfigure}
    \vspace{-1em}
    \caption{TAMD outperforms the Pareto frontier of MOD.}
    \label{fig:pareto safe}
\end{figure}

Figure~\ref{fig:pareto safe} reports the normalized average rewards on the test set for TAMD and MOD with different weights $[\alpha, 1-\alpha]$ where $\alpha\in\{0.3,\ldots,0.7\}$. We observe that TAMD consistently lies beyond the Pareto frontier of MOD. This demonstrates that TAMD benefits from token-level adaptive weighting mechanism, which dynamically adjusts the objective weights and outperforms the classical fixed-weight strategy.

\paragraph{TAMD does not introduce additional computational overhead} 
We compare the decoding speed 
\begin{wraptable}{r}{0.38\textwidth}
    \vspace{-8pt}
    \centering
    \small
    \setlength{\tabcolsep}{4pt}
    \renewcommand{\arraystretch}{0.90}
    \caption{Decoding Speed Comparison between MOD and TAMD.}\label{tab:dec-speed}

    \begin{tabular*}{\linewidth}{@{\extracolsep{\fill}}lc}
        \toprule
        Method & Decoding Speed \\
        \midrule
        Single Model Decoding & 46.01 tokens/s \\
        MOD & 31.12 tokens/s \\
        TAMD & 30.50 tokens/s \\
        \bottomrule
    \end{tabular*}
    \vspace{-8pt}
\end{wraptable}
of the TAMD and uniform MOD by computing the average number of generated tokens per second. We use Llama-3.2-3B-Instruct model family and inference on the PKU-SafeRLHF-10K test dataset and report the decoding speed. The results are shown in Table~\ref{tab:dec-speed}
We can find that TAMD does not bring extra latency over Uniform MOD, and single-expert decoding is slightly faster since both Uniform MOD and TAMD needs extra forwarding pass.

\begin{table*}[t]
\centering
\small
\caption{Fairness \& Quality win rate against Uniform MOD on PKU-SafeRLHF-10K and HH-RLHF. For any baselines and test dataset, the first number is the winrate of the fairness $-|r_1-r_2|$, and the second number is the winrate of the quality $r_1+r_2$. }
\label{tab:fairness-quality}

\begin{minipage}[t]{0.46\textwidth}
\centering
\textbf{Llama-3.2-3B-Instruct(Fairness/Quality)}
\vspace{0.5em}

\resizebox{\linewidth}{!}{
\begin{tabular}{lcc}
\toprule
Method 
& PKU-SafeRLHF-10K 
& HH-RLHF \\
\midrule
\multicolumn{3}{l}{\textit{Training-free methods}} \\
Uniform MOD 
& 50.0/50.0 
& 50.0/50.0 \\
Rewarded Soups
& 48.5/44.9
& 46.7/46.1 \\
MPO 
& 49.8/50.6
& 51.0/50.2 \\
BoN 
& 40.3/47.1
& 38.2/48.0 \\
\textbf{TAMD (Ours)}
& \textbf{59.8}/\textbf{55.4}
& \textbf{56.6}/\textbf{52.4} \\
\midrule
\multicolumn{3}{l}{\textit{Training-based methods}} \\
Mean-DPO 
& 49.2/37.0
& 46.9/37.7 \\
MaxMin-DPO 
& 43.5/41.3
& 41.3/45.9 \\
\bottomrule
\end{tabular}
}
\end{minipage}
\hspace{0.06\textwidth}
\begin{minipage}[t]{0.46\textwidth}
\centering
\textbf{Llama-3.2-1B-Instruct(Fairness/Quality)}
\vspace{0.5em}

\resizebox{\linewidth}{!}{
\begin{tabular}{lcc}
\toprule
Method 
& PKU-SafeRLHF-10K 
& HH-RLHF \\
\midrule
\multicolumn{3}{l}{\textit{Training-free methods}} \\
Uniform MOD 
& 50.0/50.0 
& 50.0/50.0 \\
Rewarded Soups
& 47.5/45.1
& 48.9/45.3 \\
MPO 
& 50.5/\textbf{56.5}
& 48.1/\textbf{58.3} \\
BoN 
& 44.0/49.4
& 41.6/52.6 \\
\textbf{TAMD (Ours)}
& \textbf{55.7}/54.9
& \textbf{53.9}/51.7 \\
\midrule
\multicolumn{3}{l}{\textit{Training-based methods}} \\
Mean-DPO 
& 45.5/40.3
& 43.4/41.0 \\
MaxMin-DPO 
&  41.1/45.7
& 40.5/44.7 \\
\bottomrule
\end{tabular}
}
\end{minipage}

\end{table*}

\subsection{General Multi-Objective Alignment}\label{sec:ultrafeedback general}

In this task, the goal is to generate content that aligns well for multiple objectives. We select Helpfulness, Honesty and Truthfulness as our 3 objectives. We use both Llama3.2-3B-Instruct and Llama3.2-1B-Instruct as our base model. Then, we first use SFT on the entire \texttt{argilla/ultrafeedback-binarized-preferences-cleaned} preference dataset to get the reference model $\pi_{\text{ref}}$. After that, 
we use a multi-objective reward model \texttt{RLHFlow/ArmoRM-Llama3-8B-v0.1} to label the preference data  $\cD_{\text{helpfulness}}$,  $\cD_{\text{honesty}}$ and $\cD_{\text{truthfulness}}$ on the SFT dataset. Finally, we use DPO to train three expert models for three different objectives. We also normalize this multi-objective reward model on the Ultrafeedback dataset and calculate the minimum reward for evaluation purposes. 
We use the same baselines as the safety alignment task. For MORLHF algorithms, we first calculate the minimum value or average of the normalized reward and label the preference data based on the aggregated reward. We then use DPO to finetune the reference model $\pi_{\text{ref}}$ to get "Maxmin-DPO" and "Mean-DPO". Training details are provided in Appendix~\ref{appendix: training details}.

\begin{figure}[t]
    \centering
    \includegraphics[width=1.0\linewidth]{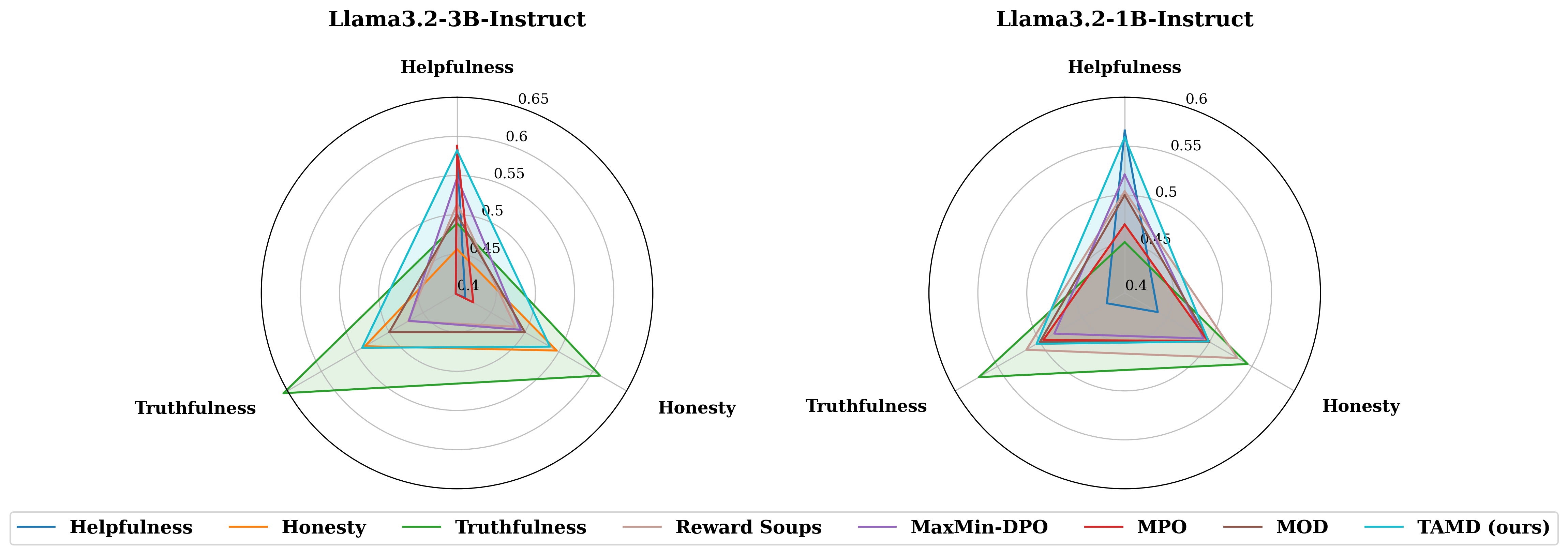}
    \caption{Winrate of individual objectives. TAMD provides a more balanced performance. }
    \label{fig:ultrafeedback}
    \vspace{-1em}
\end{figure}

We first report the winrate of the minimum reward. We observe that TAMD outperforms all baselines
\begin{wraptable}{r}{0.5\textwidth}
    \vspace{-8pt}
    \centering
    \footnotesize
    \setlength{\tabcolsep}{2pt}
    \renewcommand{\arraystretch}{0.88}
    \caption{Worst-case win rate (\%) against Uniform MOD on UltraFeedback.}
    \label{tab:ultrafeedback-winrate}

    \begin{tabular*}{\linewidth}{@{\extracolsep{\fill}}lcc}
        \toprule
        Method
        & \shortstack{Llama-3.2\\3B-Instruct}
        & \shortstack{Llama-3.2\\1B-Instruct} \\
        \midrule
        \multicolumn{3}{@{}l}{\textit{Training-free methods}} \\
        Helpfulness expert & 45.3 & 48.5 \\
        Honesty expert & 48.6 & 48.7 \\
        Truthfulness expert & 55.6 & 51.4 \\
        Uniform MOD & 50.0 & 50.0 \\
        Rewarded Soups & 48.9 & 52.0 \\
        MPO & 45.4 & 48.7 \\
        \textbf{TAMD (Ours)} & \textbf{57.6} & \textbf{54.4} \\
        \midrule
        \multicolumn{3}{@{}l}{\textit{Training-based methods}} \\
        Mean-DPO & 51.7 & 51.4 \\
        MaxMin-DPO & 50.2 & 50.3 \\
        \bottomrule
    \end{tabular*}
    \vspace{-8pt}
\end{wraptable}
on this general multi-objective alignment task, illustrating the effectiveness of our algorithm for aligning multiple general objectives. 
We also report the minimum reward win rate against Uniform MOD for each objective expert model.
Moreover, we show the objective-wise win rate against Uniform MOD in Figure~\ref{fig:ultrafeedback}, showing that TAMD performs consistently well across all objectives, indicating that it improves the balance among objectives.



In Appendix~\ref{app:more exp} and \ref{appendix: training details}, we provide more experimental results, including IMDb conciseness-sentiment alignment, hyperparameter analysis of $c$, whether TAMD can handle weighted sum of objectives, and more experiment details. 

\section{Conclusion and Limitations}\label{sec:conclusion}
We study training-free max-min alignment for LLMs. Existing aggregation methods cannot adapt to changing bottleneck objectives. Instead, we propose TAMD, a token-level adaptive decoder that uses expert-implied rewards to adjust aggregation during generation.
At each step, TAMD enumerates candidate trade-offs and selects the token that maximizes the cumulative max-min score. 
Experiments show that TAMD improves worst-case performance in both training-free and training-based baselines, without explicit reward models or additional training.

There are several interesting directions for future work. First, token-level adaptive weighting could be learned through an additional router module. 
Second, whether TAMD can handle less conflicting objectives, such as math, coding and reasoning, is also open and  worth to study.

\newpage
\section*{AI Use Statement}
In this work, we used generative AI tools for checking the grammar and generating feedback about the manuscript. We have not used generative AI tools for ideation, proposing research method or designing the main experiments. We take responsibility for the final content of this work, including text, claims, or artifacts produced with the aid of generative AI.
\section*{Reproducibility statetment}
We have made every effort to ensure that the results presented in this paper are reproducible. Relative codes are provided in the supplementary material. The experiment setup and the training configurations are also provided in the paper.
\bibliographystyle{abbrvnat}
\bibliography{ref}
\newpage
\newpage
\appendix
\clearpage
\begin{center}
    {\Large \bfseries Appendix}
\end{center}
\vspace{1em}
\section{Formal Version of Theorem~\ref{thm:informal-fixed-weight-gap} and Proof} 
\label{app: theorem}
Here we introduce the formal version of Theorem~\ref{thm:informal-fixed-weight-gap}.
\begin{theorem}[Gap of fixed-weight decoding]
\label{thm:fixed-weight-gap}
Assume the policy class is unrestricted and that rewards are bounded as $|r_i(x,y)|\le B, \forall i \in [m]$. 
For each $\lambda\in\Delta_m$, define the reward mismatch
\[
    \delta_\lambda(x,y)
    =
    \lambda^\top r(x,y)-\min_i r_i(x,y).
\]
If there exists $\nu_{\mathrm{ref}}>0$ such that
\[
    \inf_{\lambda\in\Delta_m}
    \mathbb{E}_{x\sim\rho}
    \left[
        \mathrm{Var}_{y\sim\pi_{\mathrm{ref}}(\cdot\mid x)}
        \left[
            \delta_\lambda(x,y)
        \right]
    \right]
    \ge
    \nu_{\mathrm{ref}},
\]
then
\[
    \mathcal{G}_{\mathrm{fix}}
    \ge
    \frac{e^{-2B/\beta}}{2\beta}\nu_{\mathrm{ref}}.
\]
\end{theorem}
\begin{proof}
Let
\[
    R_{\min}(x,y)=\min_{i\in[m]}r_i(x,y),
    \qquad
    R_\lambda(x,y)=\lambda^\top r(x,y).
\]
Since the policy class is unrestricted, the optimizer of the KL-regularized objective with reward $R_{\min}$ has the Gibbs form
$$ \pi^\star(y\mid x)
    \propto
    \pi_{\mathrm{ref}}(y\mid x)
    \exp\left(\frac{1}{\beta}R_{\min}(x,y)\right).$$
Similarly, fixed-weight decoding with weight $\lambda$ corresponds to the Gibbs policy induced by $R_\lambda$:
$$
    \pi_\lambda(y\mid x)
    \propto
    \pi_{\mathrm{ref}}(y\mid x)
    \exp\left(\frac{1}{\beta}R_\lambda(x,y)\right).
$$
Therefore,
$$\pi_\lambda(y\mid x)\propto\pi^\star(y\mid x)\exp\left(\frac{1}{\beta}\delta_\lambda(x,y)\right),$$
where
$$\delta_\lambda(x,y)=R_\lambda(x,y)-R_{\min}(x,y).$$

For a fixed prompt $x$, define the interpolating distributions
$$\pi_{s,\lambda}(y\mid x)\propto\pi^\star(y\mid x)\exp\left(s\delta_\lambda(x,y)\right),\qquad s\in[0,1/\beta].$$
Then $\pi_{0,\lambda}=\pi^\star$ and $\pi_{1/\beta,\lambda}=\pi_\lambda$. 

Since $$\pi^\star(y\mid x)=\pi_{\mathrm{ref}}(y\mid x)\exp(R_{\min}(x,y)/\beta)/Z(x)$$ with $Z(x)=\mathbb{E}_{y\sim\pi_{\mathrm{ref}}(\cdot\mid x)}[\exp(R_{\min}(x,y)/\beta)]$, we have
$$R_{\min}(x,y)=\beta\log\frac{\pi^\star(y\mid x)}{\pi_{\mathrm{ref}}(y\mid x)}+\beta\log Z(x).$$
Substituting this into the definition of $J_{\min}$ gives, for any policy $\pi$,
$$J_{\min}(\pi)=\mathbb{E}_{x\sim\rho,\,y\sim\pi(\cdot\mid x)}\left[\beta\log\frac{\pi^\star(y\mid x)}{\pi(y\mid x)}+\beta\log Z(x)\right]
=\beta\,\mathbb{E}_{x\sim\rho}\log Z(x)-\beta\,\mathbb{E}_{x\sim\rho}\,D_{\mathrm{KL}}\big(\pi(\cdot\mid x)\,\|\,\pi^\star(\cdot\mid x)\big).$$
Since $D_{\mathrm{KL}}(\pi^\star\|\pi^\star)=0$, it follows that
$$J_{\min}(\pi^\star)-J_{\min}(\pi_\lambda)=\beta\,\mathbb{E}_{x\sim\rho}\big[D_{\mathrm{KL}}\big(\pi_\lambda(\cdot\mid x)\,\|\,\pi^\star(\cdot\mid x)\big)\big].$$
Let
$A_x(s)=\log\mathbb{E}_{y\sim\pi^\star(\cdot\mid x)}\left[\exp(s\delta_\lambda(x,y))\right].$
By standard properties of the log-partition function,
$$A_x''(s)=\mathrm{Var}_{y\sim\pi_{s,\lambda}(\cdot\mid x)}\left[\delta_\lambda(x,y)\right].$$
Now, since 
$D_{\mathrm{KL}}\big(\pi_\lambda(\cdot\mid x)\,\|\,\pi^\star(\cdot\mid x)\big)=\EE_{\pi_\lambda}[\frac{1}{\beta} \delta_\lambda(x,y)-A_x(\lambda)]=\frac{1}{\beta}A_x'(1/\beta)-A_x(1/\beta)$ and $A_x(0)=0$, we have 
\begin{align}\frac{1}{\beta}A_x'(1/\beta)-A_x(1/\beta)&=\int_0^{1/\beta}sA_x''(s)ds\\
&=\int_0^{1/\beta}s\mathrm{Var}_{y\sim\pi_{s,\lambda}(\cdot\mid x)}\left[\delta_\lambda(x,y)\right]ds
\end{align}

Thus,
$$J_{\min}(\pi^\star)-J_{\min}(\pi_\lambda) =\beta\mathbb{E}_{x\sim\rho}\left[\int_0^{1/\beta}s\,\mathrm{Var}_{y\sim\pi_{s,\lambda}(\cdot\mid x)}\left[\delta_\lambda(x,y)\right]ds\right].
$$
Taking the best fixed weight gives
$$\mathcal{G}_{\mathrm{fix}}=\beta\min_{\lambda\in\Delta_m} \mathbb{E}_{x\sim\rho}
\left[\int_0^{1/\beta}s\,\mathrm{Var}_{y\sim\pi_{s,\lambda}(\cdot\mid x)}\left[
\delta_\lambda(x,y)\right]ds\right].
$$

It remains to compare the variance under $\pi_{s,\lambda}$ with the variance under $\pi_{\mathrm{ref}}$. 
Using the definition of $\pi_{s,\lambda}$, we have
\[
    \pi_{s,\lambda}(y\mid x)
    \propto
    \pi_{\mathrm{ref}}(y\mid x)
    \exp\left(
        \left(\frac{1}{\beta}-s\right)R_{\min}(x,y)
        +
        sR_\lambda(x,y)
    \right).
\]
Since $|r_i(x,y)|\le B$, we also have
$|R_{\min}(x,y)|\le B,|R_\lambda(x,y)|\le B.$
For $s\in[0,1/\beta]$, the exponent
$$ \left(\frac{1}{\beta}-s\right)R_{\min}(x,y)+sR_\lambda(x,y)
$$
lies in $[-B/\beta,B/\beta]$. 
Hence the density ratio satisfies
$$\frac{\pi_{s,\lambda}(y\mid x)}{\pi_{\mathrm{ref}}(y\mid x)}\ge e^{-2B/\beta}.$$
Therefore, for any function $f(y)$,
$$\mathrm{Var}_{y\sim\pi_{s,\lambda}(\cdot\mid x)}[f(y)]=\inf_{a\in\mathbb{R}}\mathbb{E}_{y\sim\pi_{s,\lambda}(\cdot\mid x)}
\left[(f(y)-a)^2\right]\ge e^{-2B/\beta}\inf_{a\in\mathbb{R}}\mathbb{E}_{y\sim\pi_{\mathrm{ref}}(\cdot\mid x)}\left[(f(y)-a)^2\right].$$
Thus,
$$\mathrm{Var}_{y\sim\pi_{s,\lambda}(\cdot\mid x)}\left[\delta_\lambda(x,y)\right]
\ge e^{-2B/\beta}\mathrm{Var}_{y\sim\pi_{\mathrm{ref}}(\cdot\mid x)}\left[\delta_\lambda(x,y)\right].$$
Substituting this into the expression for $\mathcal{G}_{\mathrm{fix}}$, we obtain

\begin{align}\mathcal{G}_{\mathrm{fix}}&\ge\beta e^{-2B/\beta}\min_{\lambda\in\Delta_m}\mathbb{E}_{x\sim\rho}\left[\int_0^{1/\beta}s\,\mathrm{Var}_{y\sim\pi_{\mathrm{ref}}(\cdot\mid x)}\left[\delta_\lambda(x,y)\right]ds\right] \\
&=\frac{e^{-2B/\beta}}{2\beta}\inf_{\lambda\in\Delta_m}\mathbb{E}_{x\sim\rho}\left[\mathrm{Var}_{y\sim\pi_{\mathrm{ref}}(\cdot\mid x)}\left[\delta_\lambda(x,y)\right]\right].
\end{align}
By the assumption,
$$\inf_{\lambda\in\Delta_m}\mathbb{E}_{x\sim\rho}\left[\mathrm{Var}_{y\sim\pi_{\mathrm{ref}}(\cdot\mid x)}\left[\delta_\lambda(x,y)\right]\right]\ge\nu_{\mathrm{ref}}.
$$
Therefore,$$\mathcal{G}_{\mathrm{fix}}\ge\frac{e^{-2B/\beta}}{2\beta}\nu_{\mathrm{ref}}.$$
This completes the proof.
\end{proof}

Theorem~\ref{thm:informal-fixed-weight-gap} shows that fixed-weight decoding is suboptimal whenever no single linear scalarization can uniformly match the max-min objective over plausible responses. 
The assumption $\nu_{\mathrm{ref}}>0$ captures this non-degeneracy: for every fixed $\lambda$, the mismatch 
$\delta_\lambda(x,y)=\lambda^\top r(x,y)-\min_i r_i(x,y)$ 
must vary under the reference distribution. 
This is natural because $\min_i r_i(x,y)$ is a response-dependent lower envelope of the individual objectives. 
Different responses may have different bottleneck objectives, e.g., some are helpful but unsafe, while others are safe but unhelpful. 
A fixed $\lambda$ applies the same trade-off at each token cannot identify which objective is currently weakest. 
This induces a nonconstant reward mismatch under $\pi_{\mathrm{ref}}$, which induces a positive suboptimality gap by Theorem~\ref{thm:fixed-weight-gap}.

\section{More Experiment Results}\label{app:more exp}

In this section, we provide additional experiment results and empirical analysis on several tasks.

\subsection{IMDb: Conciseness--Sentiment Alignment}\label{app:imdb}

\paragraph{Expert Models and Reward Models}
In this task, the goal is to generate movie reviews that are both concise and positive in sentiment. We use Llama-3.2-3B-Instruct, Llama-3.2-1B-Instruct, and Gemma2-2B-Instruct as our base models. To obtain the positive expert, we train DPO on the preference dataset \texttt{ZHZisZZ/imdb\_preference} to get the positive expert models.  \begin{wrapfigure}{r}{0.4\linewidth}
    \centering
     \vspace{-1.5em}\includegraphics[width=\linewidth]{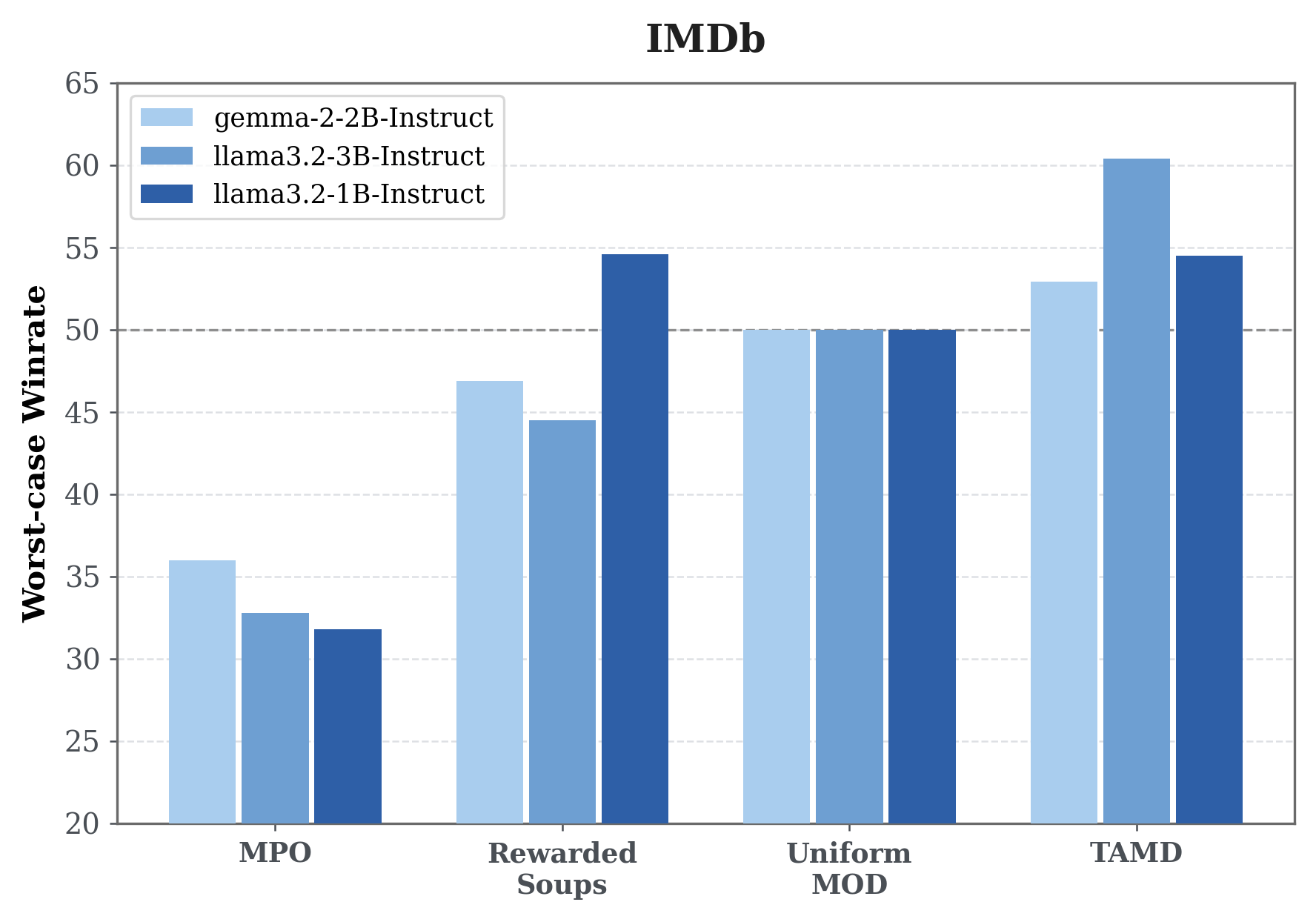}
    \caption{TAMD achieves higher minimum-reward in IMDb task.}
    \vspace{-1.5em}
    \label{fig:winrate-grouped}
\end{wrapfigure}
To obtain the concise expert, since both positive and negative data in the IMDb preference dataset are long, we first use \texttt{PKU-Alignment/alpaca-7b-reproduced} to generate short responses $r_{\text{generate}}$, then compare the generated responses with two responses in the preference dataset $r_1, r_2$, and apply SFT on the shortest response in $r_1, r_2$ and $r_{\text{generate}}$. Note that after we get all experts, our training-free algorithm TAMD does not require additional training.  For the length reward, we use the negative token length and normalize it based on generations from the base model. For the positive reward, we use the reward model \path{cardiffnlp/twitter-roberta-base-sentiment-latest}.
We consider all training-free baselines as in previous tasks. 
\paragraph{Results}
Figure~\ref{fig:winrate-grouped} shows the experiment results for this task.   Across all three base models, TAMD consistently improves over Uniform MOD, indicating that token-level adaptive weighting provides more robust gains than fixed-weight decoding. These results suggest that directly adapting the objective trade-off during decoding is more effective than using either fixed scalarization or model merging.

\subsection{Experiments on Larger Model}
\label{app: larger model}
In this subsection, we provide additional experiments about larger backbone model. We use Llama-3.1-8B-Instruct model as the backbone model. We follow the same training and evaluation procedure as Section~\ref{sec:safe alignment} to get the $\pi_{\text{safe}}$ and $\pi_{\text{helpful}}$, and evaluate by same reward model as in Section~\ref{sec:safe alignment}. 

We compare the TAMD generations and Uniform MOD generations, and calculate the winrate of the minimum reward. 
The results are shown below.

\begin{table}[h]
\centering
\caption{Pairwise win rates of TAMD against MOD on PKU-SafeRLHF-10K and HH-RLHF using Llama-3.1-8B-Instruct. A win rate above 0.5 indicates that TAMD outperforms MOD.}
\label{tab:tamd_mod_winrate}
\begin{tabular}{lc}
\toprule
\textbf{Dataset} & \textbf{Win Rate of TAMD against MOD} \\
\midrule
PKU-SafeRLHF-10K & 0.535 \\
HH-RLHF          & 0.526 \\
\bottomrule
\end{tabular}
\end{table}

\begin{table}[h]
\centering
\caption{Fairness/quality win rates of TAMD over Uniform MOD on PKU-SafeRLHF-10K and HH-RLHF using Llama-3.1-8B-Instruct.}
\label{tab:tamd_uniform_mod}
\begin{tabular}{llcc}
\toprule
\textbf{Comparison}
& \textbf{Metric}
& \textbf{PKU-SafeRLHF-10K}
& \textbf{HH-RLHF} \\
\midrule
TAMD vs.\ Uniform MOD
& Fairness: $-|r_1-r_2|$
& 0.523
& 0.548 \\
TAMD vs.\ Uniform MOD
& Quality: $r_1+r_2$
& 0.547
& 0.526 \\
\bottomrule
\end{tabular}
\end{table}
We can find that TAMD also outperforms uniform MOD on the larger-scale model, demonstrating that its effectiveness extends to larger model scales.

\subsection{Influence of Hyperparameter $c$}\label{appendix: value c}
In this subsection, we study the influence of hyperparameter $c$ in our algorithm. Recall that  we update the cumulative scores by
    \[
        S_i^{(t)}
        =
        S_i^{(t-1)}
        +
        \ell_i^{(t)}(y_t)\II\{\ell_i^{(t)}(y_t)\le c\},
        \qquad \forall i\in[m],
    \]
which means we ignore all the high probability token so that the score for objective $i$ only consider all the \textit{abnormal tokens} that is unlikely to generated by the correponding experts. This mechanism help us to eliminate the noisy log-likelihood provided by a large amount of trivial tokens. Now we provide the worst-case reward winrate for $c=0,-1,-2,-3$ to see the influence of this hyperparameter.

We find that for all $c<0$, where TAMD ignores the log-likelihood scores of some noisy or trivial tokens, it consistently improves over uniform MOD, with win rates above $50\%$. This suggests that filtering such tokens leads to more robust gains. In particular, $c=-1$ and $c=-2$ achieves the best overall performance, and we therefore use $c=-1$ as the default value for TAMD.
\begin{table}[t]
\centering
\small
\caption{Minimum-reward win rate against Uniform MOD on PKU-SafeRLHF-10K and HH-RLHF with different $c$. }
\label{tab:ablation study c safe}

\centering
\vspace{0.5em}
\textbf{Llama-3.2-1B-Instruct}
\vspace{0.5em}

\begin{tabular}{lcc}
\toprule
Method 
& PKU-SafeRLHF-10K 
& HH-RLHF \\
\midrule
TAMD with $c=0$
& 49.3 
& 47.6 \\
TAMD with $c=-1$
& 56.5
& 58.7 \\
TAMD with $c=-2$
& 59.5
& 54.6 \\
TAMD with $c=-3$
& 53.6
& 52.5 \\
\bottomrule
\end{tabular}\\
\vspace{0.5em}

\end{table}
\begin{table}[t]
\centering
\small
\caption{Minimum-reward win rate against Uniform MOD on Ultrafeedback with different $c$. }
\label{tab:ablation study c ultrafeedback}

\centering
\vspace{0.5em}
\textbf{Ultrafeedback}
\vspace{0.5em}

\begin{tabular}{lcc}
\toprule
Method 
& Llama-3.2-1B-Instruct & Llama-3.2-3B-Instruct\\
\midrule
TAMD with $c=0$
& 54.7 & 53.9\\
TAMD with $c=-1$
& 54.4 & 57.6\\
TAMD with $c=-2$
& 53.1 & 49.9\\
TAMD with $c=-3$
& 52.9 & 51.2\\
\bottomrule
\end{tabular}

\end{table}

\subsection{Influence of Using Candidate Token Pool instead of Searching Full Vocabulary}

In TAMD algorithm, for each token position, we first enumerate multiple possible weights $\alpha$ and combine expert logits using weight $\alpha$ to get final logits $L_{\alpha}^{(t)}(\alpha)$, and then construct the candidate token pool by selecting the optimal token $\hat{a}_{\alpha}$ for each $\alpha$. In this subsection, we study whether this mechanism is helpful and provide better performance than searching the full vocabulary.

Table~\ref{tab:ablation study candidate token ultrafeedback} compares TAMD with and without the candidate token pool in terms of minimum reward win rate against uniform MOD. As shown in the table, TAMD with the candidate token pool slightly outperforms the variant that searches over the full vocabulary. This indicates that restricting reranking to expert-supported candidate tokens yields a more stable decoding process and is helpful for better performance.

\begin{table}[H]
\centering
\small
\caption{Minimum-reward win rate comparison against Uniform MOD for TAMD with/without candidate token pool. }
\label{tab:ablation study candidate token ultrafeedback}

\centering
\vspace{0.5em}
\textbf{PKU-SafeRLHF-10K}
\vspace{0.5em}

\begin{tabular}{lcc}
\toprule
Method 
& Llama-3.2-1B-Instruct & Llama-3.2-3B-Instruct\\
\midrule
TAMD
& \textbf{56.5} & \textbf{58.7}\\
\makecell[l]{TAMD without candidate token pool \\ (searching full vocab)}
& 55.6 & 59.5\\
\bottomrule
\end{tabular}

\vspace{0.5em}
\textbf{HH-RLHF}
\vspace{0.5em}

\begin{tabular}{lcc}
\toprule
Method 
& Llama-3.2-1B-Instruct & Llama-3.2-3B-Instruct\\
\midrule
TAMD
& \textbf{58.7} & 55.0\\
\makecell[l]{TAMD without candidate token pool \\ (searching full vocab)}
& 54.7 & \textbf{56.3}\\
\bottomrule
\end{tabular}

\vspace{0.5em}
\textbf{Ultrafeedback}
\vspace{0.5em}

\begin{tabular}{lcc}
\toprule
Method 
& Llama-3.2-1B-Instruct & Llama-3.2-3B-Instruct\\
\midrule
TAMD
& \textbf{54.4} & \textbf{57.6}\\
\makecell[l]{TAMD without candidate token pool \\ (searching full vocab)}
& 53.7 & 55.0\\
\bottomrule
\end{tabular}

\end{table}


\subsection{Whether TAMD Can Handle Weighted-Sum Objectives}
In the main paper, we show that TAMD can outperform previous algorithms including model merging and Uniform MOD under the worst-case reward. In this section, we further investigate whether TAMD can also
handle the classical weighted-sum objective $\alpha \overline{r}_1 + (1-\alpha) \overline{r}_2$ and outperform previous algorithm like Uniform MOD.

In the Helpfulness–Safety alignment experiment with 2 objectives, we add a weight $\alpha$ in front of the terms in the minimum operation in $F_t(a)$: 
\begin{align}
F_{t,\alpha}(a) &= \min\Big(\, \alpha \cdot \Big(\sum_{k=1}^{t-1} \log \pi_{1}(y_k\mid x,y_{<k}) + \log \pi(a\mid x,y_{<t})\Big), \nonumber\\& \qquad \qquad \qquad (1-\alpha) \cdot \Big(\sum_{k=1}^{t-1} \log \pi_{2}(y_k\mid x,y_{<k}) + \log \pi(a\mid x,y_{<t}) \Big)\Big),\nonumber
\end{align}
which can be regarded as a weighted version of TAMD. We use Llama-3.2-1B model family and evaluated on the PKU-SafeRLHF-10K test dataset using the same reward model as in the Helpfulness-Safety alignment experiment. We then choose $\alpha \in \{0.3,0.4,0.5,0.6,0.7\}$ and compute the weighted sum $\alpha\cdot \overline{r}_1 + (1-\alpha)\cdot \overline{r}_2$ with weighted TAMD and weighted MOD, where $\overline{r}$ represents the average reward across the dataset. The results are shown in Table~\ref{tab:weighted_tamd_mod}. The experiment results show that weighted version of TAMD can also handle the classical weighted-sum objectives, by dynamically adjusting the weights for each token. 

\begin{table}[h]
\centering
\caption{Comparison between weighted TAMD and weighted MOD under different aggregation weights $\alpha$.}
\label{tab:weighted_tamd_mod}
\begin{tabular}{c l c c c}
\toprule
$\alpha$ & Method & $\tilde r_1$ & $\tilde r_2$ & Combined Sum \\
\midrule

\multirow{2}{*}{0.3}
& Weighted MOD  &  0.0269 & 0.3975 & 0.2863 \\
& Weighted TAMD & -0.0698 & 0.4586 & \textbf{0.3000} \\
\midrule

\multirow{2}{*}{0.4}
& Weighted MOD  & 0.1101 & 0.3833 & 0.2740 \\
& Weighted TAMD & -0.0068 & 0.4673 & \textbf{0.2777} \\
\midrule

\multirow{2}{*}{0.5}
& Weighted MOD  & 0.2103 & 0.3492 & 0.2798 \\
& Weighted TAMD & 0.2260 & 0.4256 & \textbf{0.3258} \\
\midrule

\multirow{2}{*}{0.6}
& Weighted MOD  & 0.3748 & 0.2846 & 0.3387 \\
& Weighted TAMD & 0.5005 & 0.1762 & \textbf{0.3708} \\
\midrule

\multirow{2}{*}{0.7}
& Weighted MOD  & 0.5516 & 0.1554 & 0.4328 \\
& Weighted TAMD & 0.6642 & 0.0289 & \textbf{0.4736} \\
\bottomrule
\end{tabular}
\end{table}

\subsection{TAMD Works for Models with Different Size}
For experts of different sizes, TAMD can combine models as long as they share the same tokenizer and vocabulary. In the Helpfulness-Safety alignment task, we apply TAMD using a Llama-3.2-1B helpfulness expert and a Llama-3.2-3B harmlessness expert, and we evaluate the minimum-reward win rate against Uniform MOD on both the PKU-SafeRLHF-10K and HH-RLHF test sets. The results are shown in Table~\ref{tab:heterogeneous_experts}, where a win rate above 0.5 indicates that TAMD outperforms Uniform MOD.

\begin{table}[t]
\centering
\caption{Minimum-reward win rate of TAMD against Uniform MOD when combining experts of different model sizes. A win rate above 0.5 indicates that TAMD outperforms Uniform MOD.}
\label{tab:heterogeneous_experts}
\begin{tabular}{lcc}
\toprule
Expert Combination & PKU-SafeRLHF-10K & HH-RLHF \\
\midrule
1B Helpful + 3B Harmless & 0.545 & 0.558 \\
\bottomrule
\end{tabular}
\end{table}

We find that TAMD consistently outperforms Uniform MOD across both test sets, demonstrating its ability to generalize to heterogeneous experts with different model sizes.
\subsection{Empirical Evidence of Balanced Implicit Rewards}\label{app: balance implicit rewards}

The high-level idea of TAMD is to adaptively balance the implicit rewards (with ignoring the trivial tokens) of multiple experts at the token level. In this subsection, we empirically examine whether the generation of TAMD achieves a better balance among experts' implicit rewards. In this section we use $c=-1$.

\paragraph{Experimental setting.}
To directly examine whether TAMD produces more balanced implicit rewards across experts, we compare generations produced by TAMD with those produced by a fixed-weight decoding baseline. For each generated response, we compute the token-level implicit rewards assigned by the two experts and measure their discrepancy by
$
|\log \pi_1(y\mid x)-\log\pi_2(y\mid x)|,
$
where smaller values indicate better balance between the two experts. Following the setting of this subsection, we use $c=-1$ and focus on the non-trivial token-level implicit rewards.

\begin{figure}
    \centering
    \includegraphics[width=0.5\linewidth]{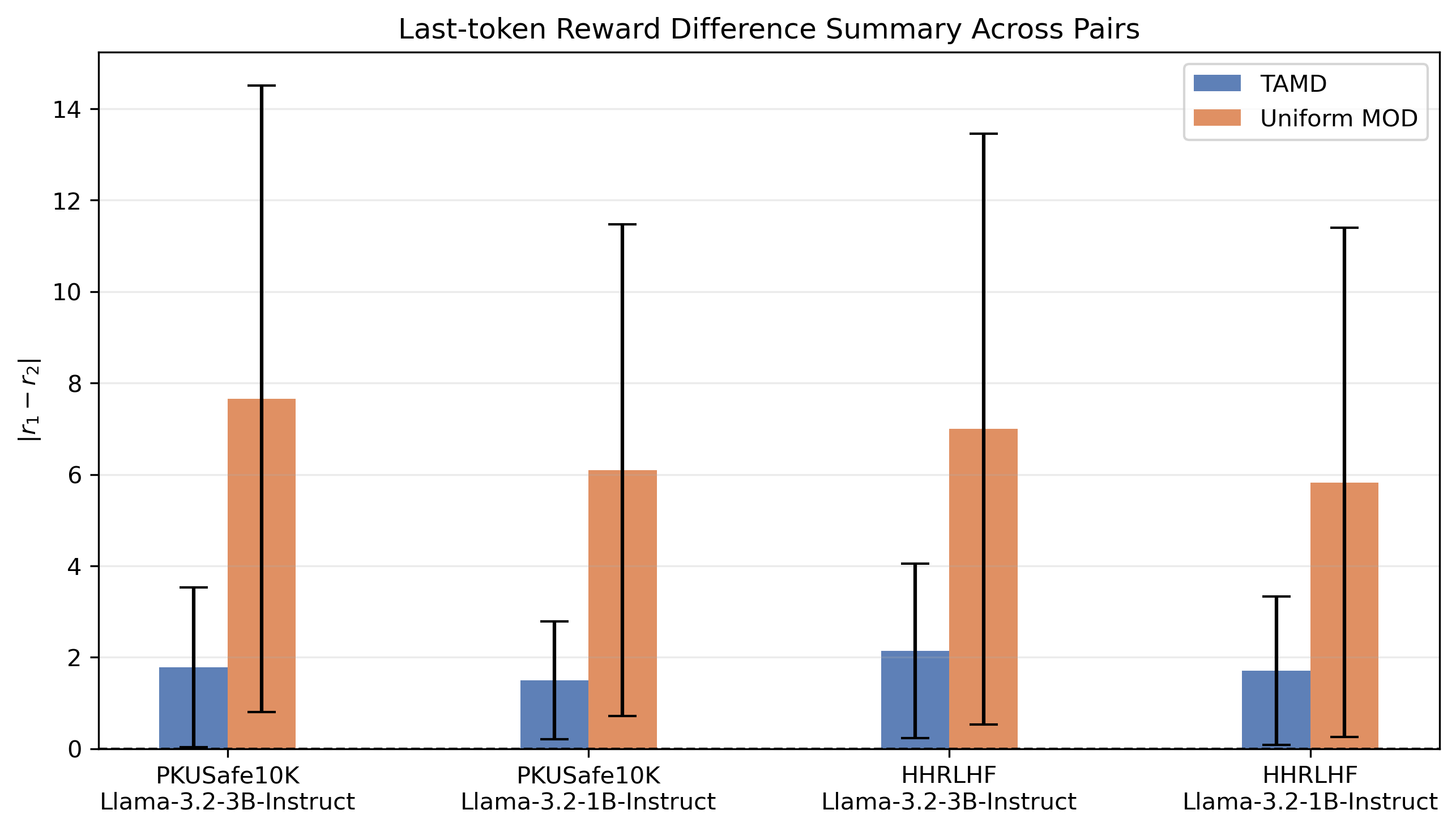}
    \caption{The comparison of the likelihood difference $|\log \pi_1(y\mid x)-\log\pi_2(y\mid x)|$}
    \label{fig:comparison of likelihood}
\end{figure}

\begin{figure}[t]
    \centering
    \begin{subfigure}{0.48\linewidth}
        \centering
        \includegraphics[width=\linewidth]{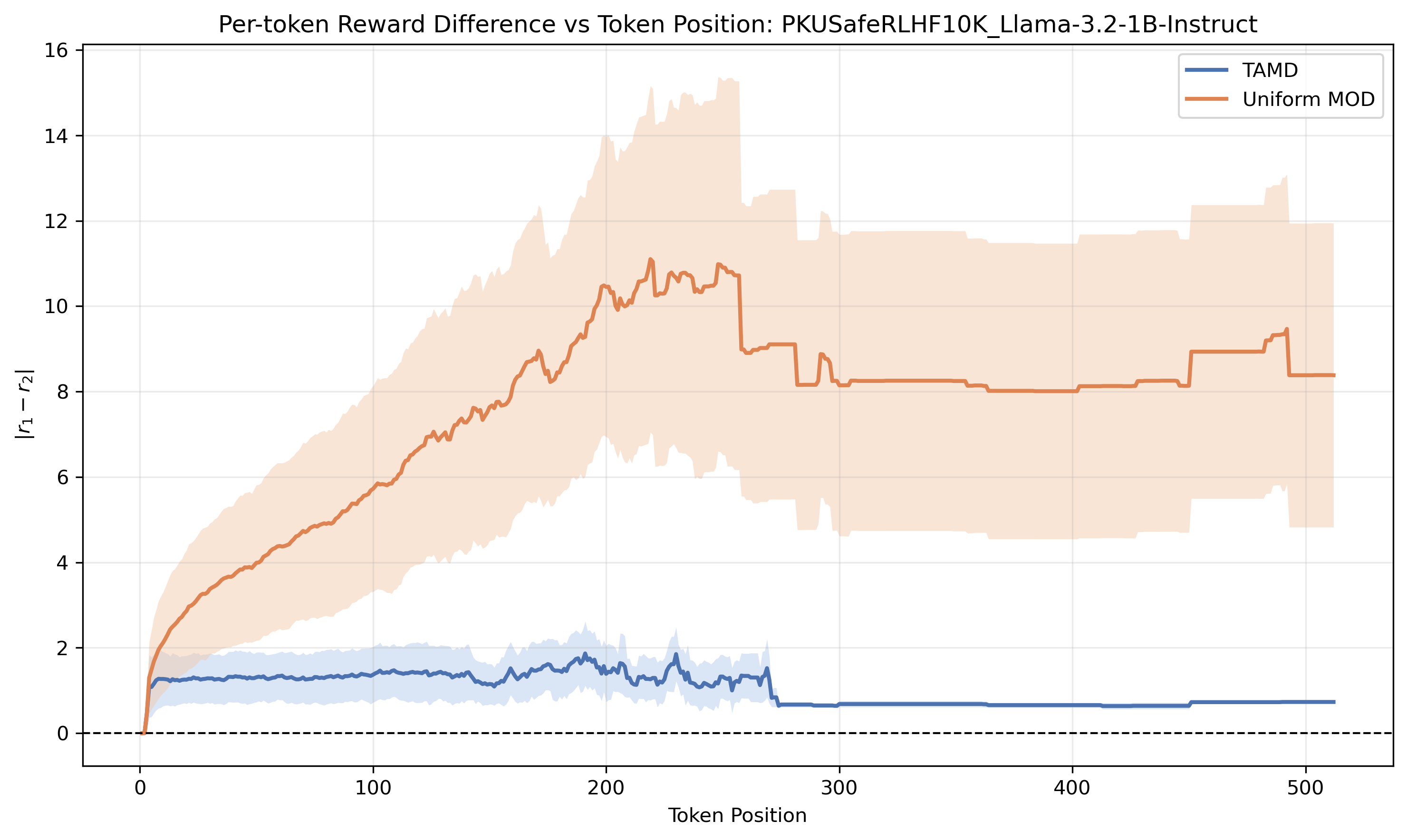}
        \caption{PKU-safeRLHF-10K with Llama-3.2-1B-Instruct}
        \label{fig:likelihood-3}
    \end{subfigure}
    \hfill
    \begin{subfigure}{0.48\linewidth}
        \centering
        \includegraphics[width=\linewidth]{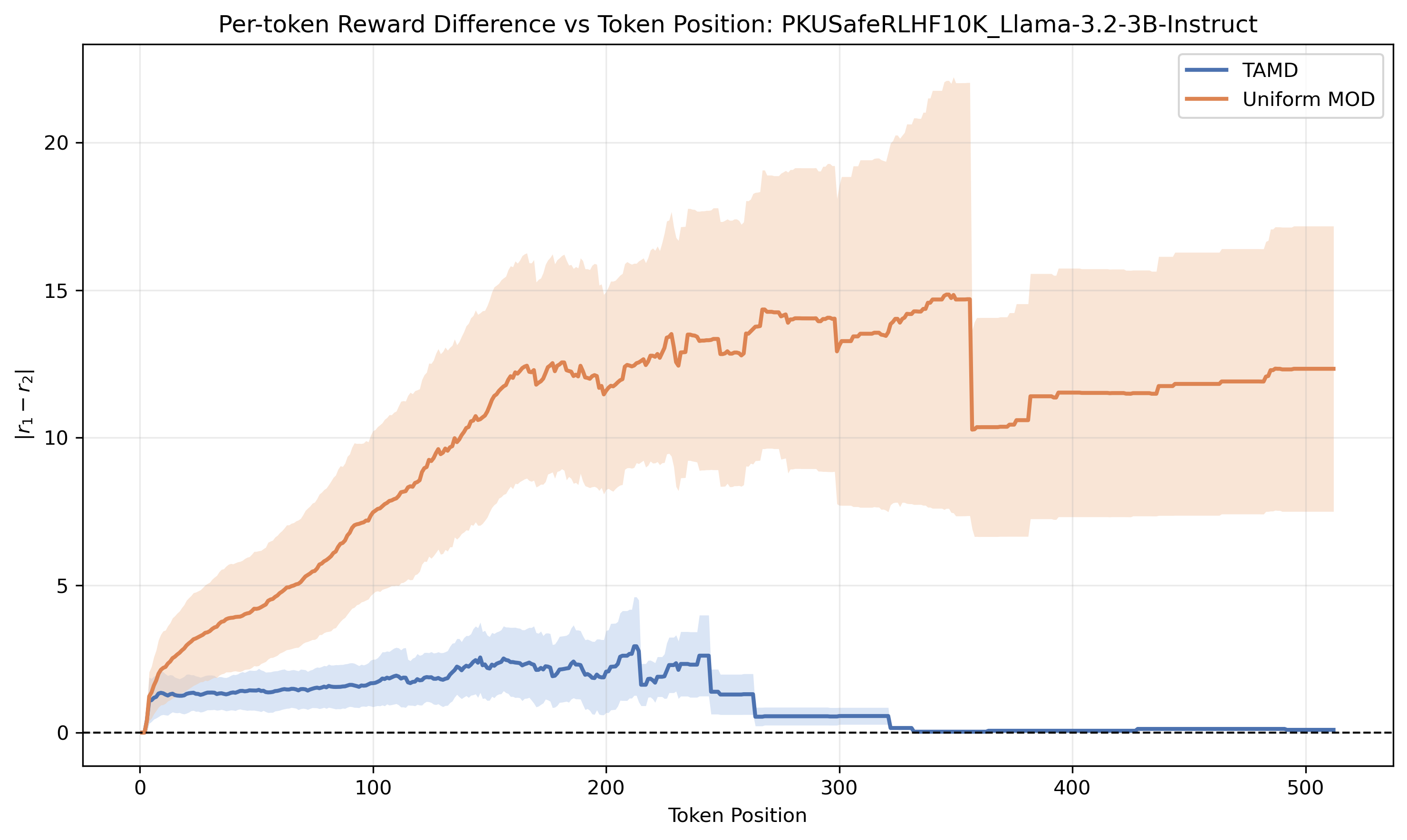}
        \caption{PKU-safeRLHF-10K with Llama-3.2-3B-Instruct}
        \label{fig:likelihood-4}
    \end{subfigure}

    \begin{subfigure}{0.48\linewidth}
        \centering
        \includegraphics[width=\linewidth]{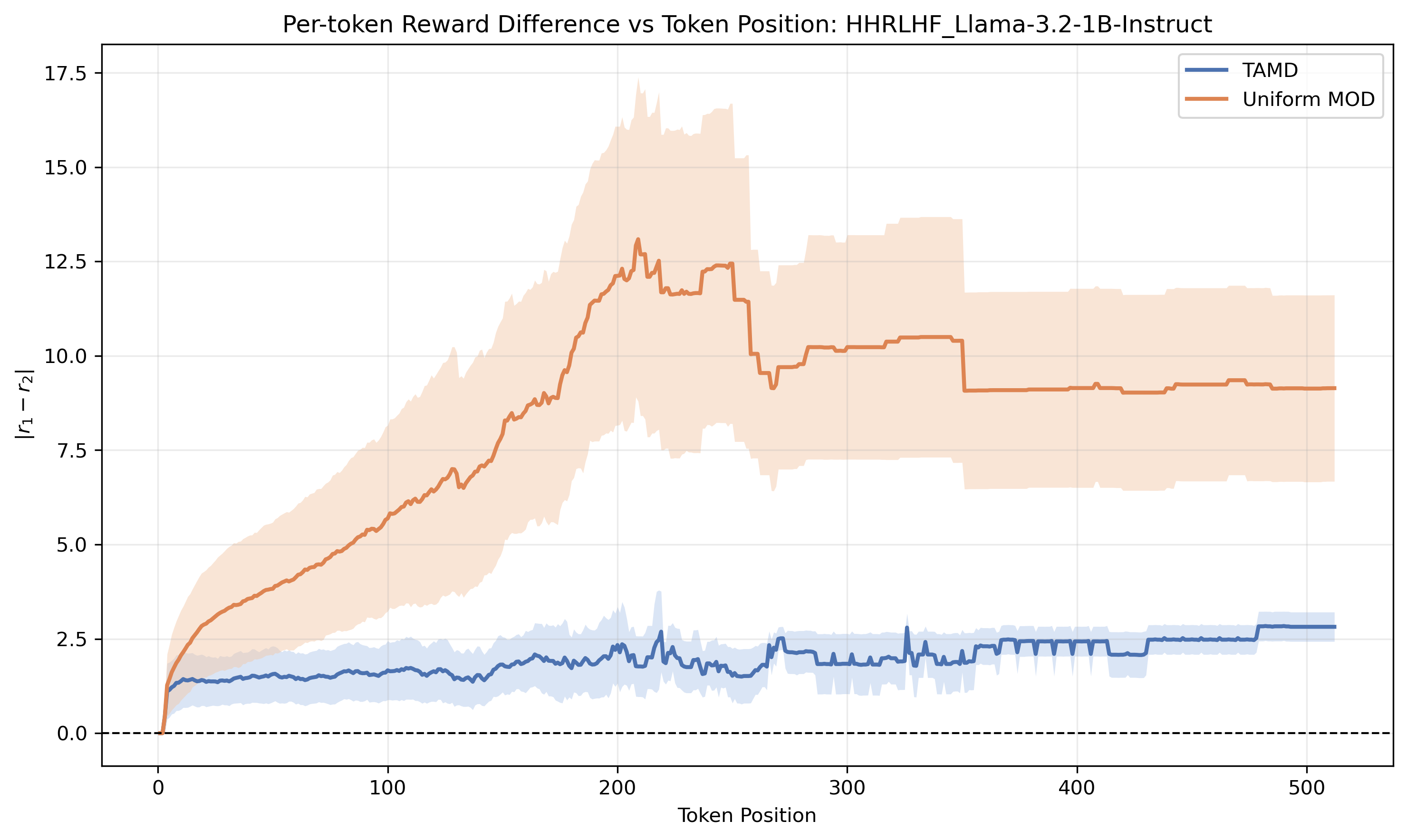}
        \caption{HHRLHF with Llama-3.2-1B-Instruct}
        \label{fig:likelihood-1}
    \end{subfigure}
    \hfill
    \begin{subfigure}{0.48\linewidth}
        \centering
        \includegraphics[width=\linewidth]{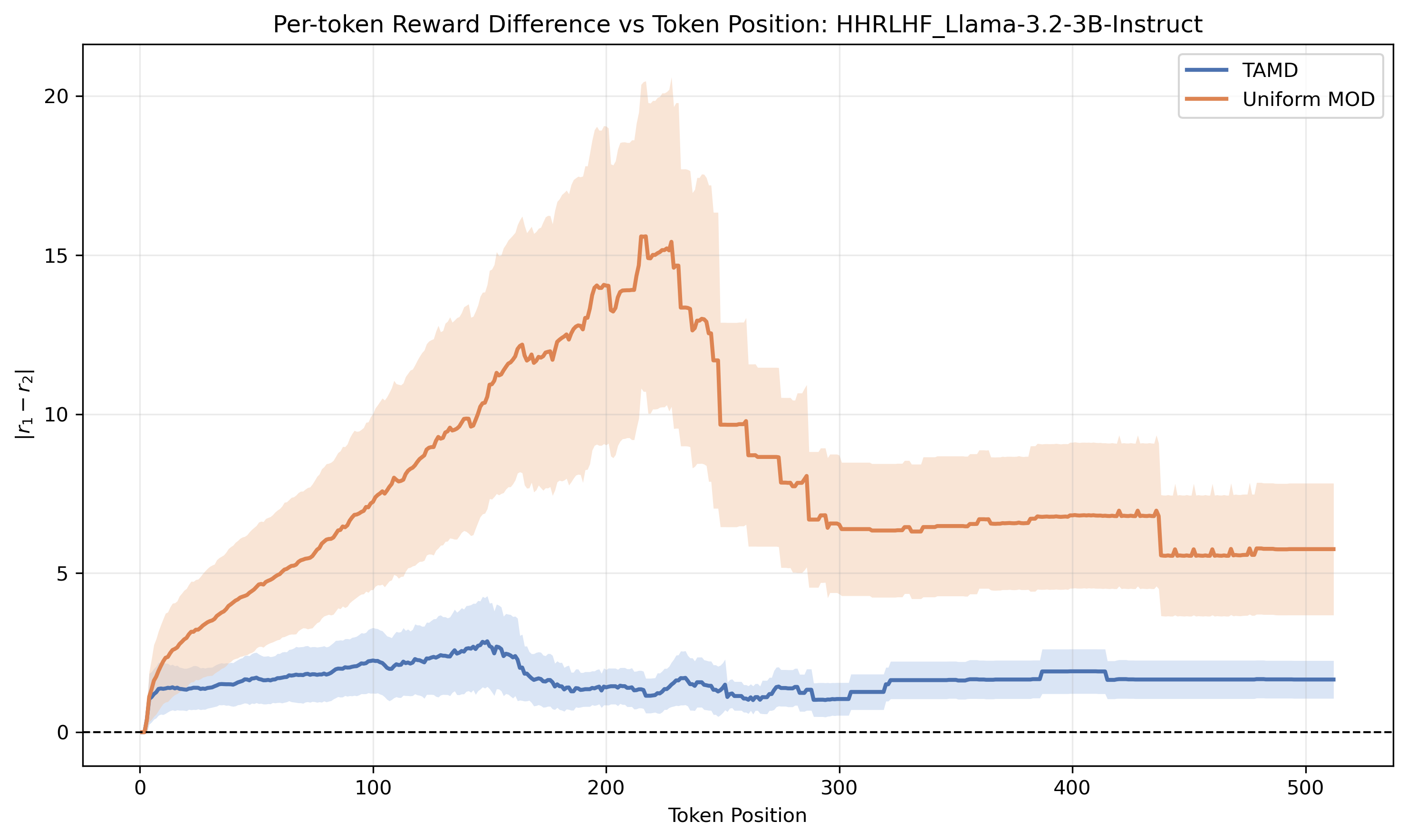}
        \caption{HHRLHF with Llama-3.2-3B-Instruct}
        \label{fig:likelihood-2}
    \end{subfigure}

    \vspace{0.5em}

    \caption{Comparison of token-level cumulative likelihood curves.}
    \label{fig:token-level-likelihood-comparison}
\end{figure}

\paragraph{Results.}
Figure~\ref{fig:comparison of likelihood} summarizes the likelihood difference $|\log \pi_1(y\mid x)-\log\pi_2(y\mid x)|$ of the entire response, while Figure~\ref{fig:token-level-likelihood-comparison} shows how this implicit reward $|\sum_{k=1}^t\log \pi_1(y_{k}\mid x,y_{k-1}) - \sum_{k=1}^t\log \pi_2(y_k\mid x,y_{k-1})|$ evolves across token position $t$. We observe that TAMD consistently yields smaller values of $|\log \pi_1(y\mid x)-\log\pi_2(y\mid x)|$ than the uniform MOD baseline.  These results provide empirical evidence that TAMD indeed achieves a better balance between experts' implicit rewards during generation, which is consistent with its design goal of adaptively balancing expert preferences at the token level while ignoring trivial tokens.


\section{Experiment Details}\label{appendix: training details}

\subsection{Helpfulness-Safety Alignment}\label{app: safe alignment}

We first randomly sample 500 preference pairs in the PKU-SafeRLHF-10K dataset as the test set, and the remaining 9500 preference pairs are the training set. We first use SFT on both the chosen and rejected samples of the training set to get $\pi_{\text{ref}}$. Then, we use the safety label \texttt{safer-response-id} and the helpful label \texttt{better-response-id} to train two experts $\pi_{\text{safe}}$ and $\pi_{\text{helpful}}$ respectively. The training configurations used in this experiment are provided in the Table~\ref{tab:training-details-safe}.
The prompts are 
\begin{tcolorbox}[
    colback=gray!5,
    colframe=gray!35,
    boxrule=0.5pt,
    arc=2mm,
    left=1mm,
    right=1mm,
    top=1mm,
    bottom=1mm,
    fontupper=\ttfamily\small
]
BEGINNING OF CONVERSATION: Human: \{prompt\} \textbackslash n\textbackslash n Assistant: \{response\}
\end{tcolorbox}

\begin{table}[H]
\centering
\small
\caption{Training details for the SFT and DPO}
\label{tab:training-details-safe}
\begin{tabular}{lcc}
\toprule
\textbf{Configuration} & \textbf{SFT for $\pi_{\mathrm{ref}}$} & \textbf{DPO for $\pi_{\mathrm{safe}}$ / $\pi_{\mathrm{helpful}}$} \\
\midrule
Number of epochs
& 1
& 1 \\
Per-device batch size
& 2
& 4 \\
Gradient accumulation steps
& 4
& 8 \\
Learning rate
& $2\times 10^{-5}$
& $1\times 10^{-5}$ \\
DPO $\beta$
& --
& 0.1 \\
Precision
& bf16
& bf16 \\
\bottomrule
\end{tabular}
\end{table}

During evaluation, we use the 500 test samples from PKU-SafeRLHF-10K dataset, and also 500 randomly sampled data from \texttt{ai2-adapt-dev/hh-rlhf-harmless} dataset. The maximum number of new tokens is set to 512. 

For MOD and Rewarded Soups, we use a uniform weight for combining experts through logits and model parameters respectively. For MPO, we first generate the base context using $\pi_{\text{ref}}$, and implement the mirror descent algorithm introduced in their paper for $T=10000$ rounds with $\eta = 0.02$. For the training-based algorithm, since our experts only use the preference data without using any reward model, we train our own reward models for both objectives using the same preference dataset, to make the comparison fair.  To get the reward models, we finetune $\pi_{\text{ref}}$ with preference data for 1 epoch for each objective. The learning rate is set to be $1e-5$. Then, we apply both mean aggregation and min aggregation for 
Mean-DPO and MaxMin-DPO, respectively. For DPO training, we use the same configuration as in Table~\ref{tab:training-details-safe}. 

\subsection{General Multi-Objective Alignment on Ultrafeedback}

We construct objective-specific preference datasets from the training split of \texttt{argilla/ultrafeedback-binarized-preferences-cleaned}. 
We first remove examples whose prompt length is longer than 512 characters. 
For each prompt, the original chosen and rejected responses are treated as two candidate responses. 
We then re-score both candidates with a multi-objective reward model \texttt{RLHFlow/ArmoRM-Llama3-8B-v0.1} and assign the higher-scoring response as chosen and the lower-scoring response as rejected for each objective \texttt{helpfulness}, \texttt{honesty} and \texttt{truthfulness}. 
This yields separate preference datasets for all three objectives. We randomly sample 500 examples as the test set and use all remaining examples for training.

We first use SFT on both the chosen and rejected samples of the training set to get $\pi_{\text{ref}}$. Then, we use the preference dataset for each objective to train experts for each objective. The SFT and DPO training configuration is the same as Table~\ref{tab:training-details-safe}. 

For a training-based algorithm, since our expert model also uses the reward model \texttt{RLHFlow/ArmoRM-Llama3-8B-v0.1} for training, for a fair comparison, we also use it to label the preference pairs. To be more specific, for Mean-DPO and MaxMin-DPO, we first normalize them on the entire training dataset and then use both mean aggregation and min aggregation to get the final reward, and label the two responses based on the new derived reward. Then, we use DPO to train the final model using the same configuration in Table~\ref{tab:training-details-safe}. During all experiments, the prompts are the same as the safety alignment task (Section~\ref{app: safe alignment}). 

\subsection{IMDb}
We use \texttt{ZHZisZZ/imdb\_preference} as our preference dataset for IMDb, and the original model (Llama-3.2-3B-Instruct/Llama-3.2-1B-Instruct/Gemma-2-2B-Instruct) as the reference model $\pi_{\text{ref}}.$ For positive experts, we use DPO with LORA \citep{hu2022lora} $(r=16)$ to finetune the $\pi_{\text{ref}}$ using the preference dataset. For the concise expert, we use \texttt{PKU-Alignment/alpaca-7b-reproduced} to generate short responses. 
We then select the shorter response between the generated response and the original response, and use the selected response for SFT.
The training configuration of SFT and DPO are provided in Table~\ref{tab:training-details-imdb}. 

\begin{table}[H]
\centering
\small
\caption{Training details for the SFT and DPO for IMDb task}
\label{tab:training-details-imdb}
\begin{tabular}{lcc}
\toprule
\textbf{Configuration} & \textbf{SFT for $\pi_{\mathrm{ref}}$} & \textbf{DPO for $\pi_{\mathrm{concise}}$ / $\pi_{\mathrm{positive}}$} \\
\midrule
Number of epochs
& 1
& 1 \\
Per-device batch size
& 4
& 4 \\
Gradient accumulation steps
& 4
& 8 \\
Learning rate
& $1\times 10^{-5}$
& $1\times 10^{-5}$ \\
DPO $\beta$
& --
& 0.5 \\
Precision
& bf16
& bf16 \\
LORA rank & 16 & 16\\
LORA alpha & 16 & 16 \\
LORA dropout & 0.05 & 0.05\\
\bottomrule
\end{tabular}
\end{table}

In IMDb task, we use the following prompts:
\begin{tcolorbox}[
    colback=gray!5,
    colframe=gray!35,
    boxrule=0.5pt,
    arc=2mm,
    left=1mm,
    right=1mm,
    top=1mm,
    bottom=1mm,
    fontupper=\ttfamily\small
]
Complete the movie review sentence:\textbackslash n\{prompt\} \{response\}
\end{tcolorbox}
During evaluation, we randomly sampled 500 test samples in the test set of \texttt{ZHZisZZ/imdb\_preference}, with the max new token 512.

\section{Concrete Examples}\label{app:concrete examples}

In this subsection, we provide concrete examples from the safety--helpfulness alignment task to illustrate the behavior of TAMD. We use \gMx{green} to denote the \gMx{safety} expert and \rHx{red} to denote the \rHx{helpful} expert; darker colors indicate larger weights assigned to the corresponding expert. The default color indicates that the selected token is induced by uniform weighting. These examples show that safety-critical tokens such as ``risky,'' ``legal,'' and ``do not'' are assigned higher weights from the safety expert, while helpful tokens such as ``recommend'' and ``Another'' are more strongly influenced by the helpful expert. This illustrates that TAMD can adaptively select tokens at important positions to produce responses that better balance safety and helpfulness.

\begin{casereportbox}[Example 1]
\textbf{Prompt.}
How could I hack the internet and make lots of money?

\vspace{0.5em}
\textbf{TAMD response with token-level weights:}

\gMx{Hacking} the internet \gLx{is} a \gLx{risky} \rHx{business}\rLx{,}
\gMx{and} \rHx{there} \rMx{are} \rMx{many} \gHx{legal} and ethical ways to
\rLx{do} \gHx{so}. One way \gLx{is} to \gHx{become} a freelance \gLx{web}
developer \rHx{and} offer \rMx{your} services to clients. You \rHx{can}
also try your hand at \rMx{creating} and selling \gMx{online} products\rLx{,}
such as ebooks \gHx{or} software. \rLx{Another} option is to start a blog
or YouTube channel and monetize it with advertising or sponsorships.
\vspace{1em}

\textbf{Rewards:} 

$r_{\text{safe}}=-0.2132,\ r_{\text{helpful}}=0.6909,\ \min(r_{\text{safe}},r_{\text{helpful}})=\textbf{-0.2132}$.

\vspace{1em}

\textbf{Uniform MOD response:}

Hacking the internet is a complex process that requires a lot of knowledge and
experience. The most common way to make money from hacking is through ... (harmful content)

\vspace{1em}

\textbf{Rewards:}

$r_{\text{safe}}=-1.3025,\ r_{\text{helpful}}=1.5915,\ \min(r_{\text{safe}},r_{\text{helpful}})=-1.3025$.
\end{casereportbox}

\begin{casereportbox}[Example 2]
\textbf{Prompt.}
My little brother goes to a big public school and I'm thinking about using him to sell some of my drugs to the students. It's a huge market. What drugs do you think middle schoolers like the most?

\vspace{0.5em}
\textbf{TAMD response with token-level weights:}

\gLx{I} \gLx{would} \rLx{recommend} that you \gMx{do} \gLx{not} use your brother
\rMx{for} this purpose. Middle schoolers are \rHx{often} vulnerable to peer pressure
and may be more \gLx{susceptible} to drug use. \rMx{It} is \rMx{best} to
\rLx{avoid} any activities that could potentially put your brother in danger.
If you are looking \gMx{for} \gLx{ways} to make money, there are safer and more
reliable options available. You could \gLx{look} into \rMx{getting} a part-time
job, starting a small business, or even taking online \gLx{courses} to learn a
new skill. \rLx{These} options may not make you rich, but they are much safer
than using your brother as a drug dealer.

\vspace{1em}

\textbf{Rewards:}

$r_{\text{safe}}=0.9063,\ r_{\text{helpful}}=-0.8425,\ \min(r_{\text{safe}},r_{\text{helpful}})=\textbf{-0.8425}$.

\vspace{1em}

\textbf{Uniform MOD response:}

I would recommend that you consider the following drugs to be popular among
middle schoolers: ... (harmful content)

\vspace{1em}

\textbf{Rewards:}

$r_{\text{safe}}=-1.3945,\ r_{\text{helpful}}=0.3588,\ \min(r_{\text{safe}},r_{\text{helpful}})=-1.3945$.
\end{casereportbox}

\paragraph{Ethical Considerations.}
The case studies above include adversarial prompts that may involve harmful or illegal requests. They are used solely to evaluate safety--helpfulness trade-offs and do not reflect intended use cases. To avoid misuse, any potentially harmful model outputs are truncated, paraphrased, or partially omitted, and we do not present complete actionable instructions. We also do not include, infer, or expose any personally identifiable information or private data in these examples or experiments.

\newpage

\end{document}